# Automated Arabic Employment Contract Compliance Review under the Saudi Labor Law: The AraEmpCont Dataset and a Comparison of Fine-Tuning, RAG, and Hybrid LLM Approaches

Lulwah Al-Harigy[1*], Hana Al-Nuaim[1]

[1]Department of Computer Science, Faculty of Computing and Information Technology, King Abdulaziz University, Jeddah, Saudi Arabia

*** Correspondence:**
Lulwah Al-Harigy
lalharigy@kau.edu.sa

## ABSTRACT

Many organizations lack access to specialized legal expertise for reviewing the compliance of employment contracts that is either unavailable or prohibitively expensive, while manual review is slow and error-prone. To our knowledge, no prior research has addressed automated compliance checking for Arabic employment contracts governed by the Saudi Labor Law, and no specialized datasets exist for this purpose. This research introduces AraEmpCont, the first publicly released LLM-generated (GPT-4.1) dataset for clause-level compliance checking of Arabic employment contracts under the Saudi Labor Law. AraEmpCont comprising 627 clauses for fine-tuning and 227 expert-validated clauses for evaluation (93.6% reviewer agreement on 250 candidate clauses). The proposed system integrates Large Language Models (LLM) with Retrieval-Augmented Generation (RAG) and FAISS-based vector retrieval over the Saudi Labor Law corpus, providing explicit legal grounding through in-prompt article citations. To evaluate the proposed system, four experimental approaches using Baseline, Fine-tuned, RAG, and Hybrid, were assessed across eighteen model configurations using six metrics: Factual Correctness, Answer Accuracy, Semantic Similarity, Exact Match, Answer Relevancy, and BLEU Score. The Hybrid approach, combining a fine-tuned GPT-4.1 or GPT-4.1-mini model with RAG and a self-critique validation mechanism, achieved the best results, with up to 98.4% semantic similarity, 78.7% factual correctness, and 72.6% answer accuracy, completing each contract in 40–45 seconds at $0.12–$0.22 per contract, compared to 0.5–2 hours at $266–$533 per hour for senior lawyers. RAG integration improved answer accuracy by 9.4–85.6% and factual correctness by 11.3–74.3% across all configurations. These results demonstrate the feasibility of AI-assisted Arabic legal compliance verification as a scalable, cost-effective decision-support tool for organizations operating under the Saudi Labor Law.

# 1. INTRODUCTION

In recent years, AI and LLMs have evolved from specialized research into a general-purpose technology driving innovation across the public and private sectors, including healthcare, education, finance, and legal services (Maslej et al., 2025; Siino et al., 2025).

As the digital tools touch almost every domain and sector, the legal sector has been reshaped by AI by increasingly being used to streamline legal procedures, enhance efficiency, and deliver more effective services (Quteishat et al., 2024). Integrating natural language processing (NLP) and legal processes has the potential to alter how practitioners and judges operate, manage dispute resolution, and gather case information for decision-making (Siino et al., 2025). The legal Applications now cover the entire lifecycle of a legal practice starting from rapid legal research and case-law analysis; electronic discovery and evidence verification to contract review and clause extraction; compliance monitoring and organizational mapping; and case management (Quteishat et al., 2024). By automating tasks that require human intensive effort, such as document review and case analysis, AI allows lawyers to focus on higher-value activities, including strategy, advising, and negotiation. Furthermore, AI-powered predictive analytics can help assess case trajectories, estimate settlement ranges, and guide litigation strategy with unprecedented precision (Quteishat et al., 2024).

Employment contracts are widely used to formalize the terms agreed between employers and their employees. Identifying invalid or unfair clauses in these agreements requires extensive knowledge of legal principles and specific language of the legal field. The dramatic increase in the number of contracts that organizations must process has made manual reviewing clause-by-clause individually an impractical and extremely costly task for both legal departments and law firms. As a result, the automated classification of legal clauses using NLP and AI has emerged as a significant area of academic research and a growing requirement in the legal and business sector (Katz et al., 2023). Recent developments in the areas of NLP and AI offer a promising path for enhancing contract reviewing and evaluation processes (Wardas and Matthes, 2025). AI and ML are revolutionizing the fields of legal documents, contract review, and the legal compliance automation across legal systems worldwide. The integration of AI into legal practice represents a fundamental shift, transitioning from traditional, labor-intensive methods to cost-effective, scalable automated solutions, thereby opening new avenues for research into key areas that remain largely unexplored (Somwanshi et al., 2024).

AI applications in the legal field are expanding to encompass various areas, including contract drafting, clause extraction, risk assessment, compliance verification, and the prediction of legal outcomes (Shaligar et al., 2024). Notably, there is a clear gap in exploratory and empirical studies examining the capabilities of Generative AI (GenAI) and LLMs to identify and detect legal issues (Martin et al., 2024)**.** Addressing this gap is crucial for understanding when and how generative models can responsibly enhance legal analysis, moving beyond mere retrieval and summarization, while incorporating necessary safeguards to mitigate risks such as bias, privacy violations, and ambiguity.

The Arabic language, spoken across Arab world, whose population approaches 500 million (World Bank, 2024), serves as a prime example of the urgent need for multilingual LLM capabilities. Consequently, both bilingual and Arabic-specific LLMs, ranging from closed-source to open-source models, have been released (Al-Khalifa et al., 2025). While English-speaking users have benefited from these advancements, the Arabic speaking-world faces challenges in developing Arabic-specific LLMs (Al-Khalifa et al., 2025)**.** Parallel to the progress made in Arabic LLMs, corresponding efforts have emerged to establish comprehensive benchmarks for evaluating Arabic language performance (Alzubaidi et al., 2025). Developing an Arabic-specific benchmark model presents unique challenges due to data scarcity and limited diversity of Arabic web content which increase the cost and effort required for benchmark creation. To overcome these limitations, researchers adopted three primary methodologies: translating established English benchmarks into Arabic, generating synthetic data utilizing advanced LLMs, and the compiling original Arabic content. However, each methodology entails significant trade-offs; translation can yield benchmarks that are culturally incompatible, thereby compromising the robustness evaluation processes. Synthetic generation risks propagating the bias of the generating model and may result in questions that encourages circular reasoning. Both methodologies face challenges regarding cultural misalignment, often necessitating extensive human verification and iterative refinement (Alzubaidi et al., 2025).

The power of LLMs relies on their ability to learn from huge amounts of unlabeled data during pre-training. Annotating massive amounts of data is time-consuming and costly, as it requires, domain specialists, an approach that is incompatible with the rapid growth of data and expansion rate of the model parameters. On the other hand, restrictions imposed on data crawling from various applications and websites have led the researchers to employ new techniques as generating new datasets (Kumar et al., 2024) or translating existing ones (Alzubaidi et al., 2025) to speed up model iteration and lower annotation expenses. However, translating datasets between languages often affects meaning due to language-specific semantics and pragmatics. The effect is especially pronounced in legal corpora, where jurisdictional laws and regulated terms differ across countries (Stepanova et al., 2018). Another approach employed by researchers is generating synthetic data from generative AI to increase the size of the dataset or even generate new dataset. In contrast, synthetic data should be treated with caution: due to LLM hallucinations and other errors, it often requires domain-expert curation and validation (Veselovsky et al., 2023).

The use of AI in the legal field comes with both benefits and drawbacks. Given these risks, expert human-in-the-loop (HITL) oversight remains necessary to verify the accuracy and contextual validity of automated contract review (Martin et al., 2024). One key part of this is making sure the data we use to train AI systems is correct and relevant. This is where human oversight is crucial, especially when AI is reviewing contracts.

Therefore, the objective of this research was to design a system to automate the review of user-submitted contracts, analyzing them clause by clause, and compare them against the Saudi Labor Law. The system aims to highlight strengths and weaknesses, identify non-compliant or missing clauses while citing relevant legal articles, and provide clear, actionable recommendations. The proposed system’s role extends beyond mere clause classification to include providing legal explanations such as citing relevant articles from the Saudi Labor Law. Furthermore, the proposed system generates a summary report of the revised clauses. For the sake of this research, an AraEmpCont benchmark dataset is generated, using GPT-4.1 and few-shot seeds of Arabic clauses from real employment contracts under the Saudi Labor Law, to train and validate the proposed system. AraEmpCont consists of 627 generated clauses for training and 227 expert-validated clauses for testing the proposed system. The proposed system aims to help legal professionals, HR teams, and compliance officers to reduce time and cost in determining whether individual contract clauses comply with or violate labor regulations. The contributions of this research are as follows:

1- Introduce AraEmpCont dataset (627 training +227 expert-validated test clauses; Al-Harigy, 2026)

2- A RAG+fine-tuning pipeline with article level citations

3- A controlled comparison of 18 configurations

4- A cost/time analysis

This paper is organized as follows: Section 2 will review the related works for using AI and LLM in Arabic contract reviews, as well as publicly available datasets of employment contracts. Section 3 will explain the methodology and the different phases involved in designing the proposed system, while Section 4 will discuss the system evaluation. Section 5 will address data analysis and results, and Section 6 will present the conclusion and the future work.

## 2. LITERATURE REVIEW

This section addresses the intersection of LLMs, Gen AI, and legal technology, focusing specifically on the review and drafting of employment contract. The rapid evolution of LLM and Retrieval Augmented Generation (RAG) technology has opened new possibilities for automating complex legal document analysis tasks that traditionally required specialized human expertise. This section reviews prior works across five interconnected areas that collectively motivate and contextualize the proposed system: (1) the available employment contract benchmark datasets, (2) the development of clause classification and recommendation systems, (3) integrating NLP in Arabic legal domain, (4) the performance of LLM on reviewing legal contracts, and (5) the benchmark and specialized legal architecture . Through this review, we identify the critical gaps that the present work addresses: the absence of specialized Arabic employment contract datasets, the lack of automated compliance verification systems for the Saudi Labor Law, and the limited systematic evaluation of LLMs on Arabic legal text.

### 2.1 Employment Contract Datasets and Benchmarks

The huge advancements in AI led to growing interest in its applications in legal sector, such as contract analysis and review; however, most publicly available datasets are in English and focus on commercial agreement rather than employment contracts. Hendrycks *et al.* (2021) introduced the “Contract Understanding Atticus Dataset” (CUAD), an English language dataset annotated by experts to automate legal contract review. The dataset comprises 510 contracts across 25 types, containing 13,101 annotations distributed among 41 categories such as Governing Law, Anti-Assignment, Renewal Term (Hendrycks et al., 2021). CUAD was designed for extractive question answering, independent of any specific law system, used for evaluating the contracts. While CUAD considered as a foundational benchmark for contract analysis, it is restricted to English contracts with no multilingual or Arabic support. The dataset focuses exclusively on clause extraction without performing legal reasoning, and it lacks the ability to verify compliance with jurisdictional requirements such as those mandated by the Saudi Labor Law.

ContractNLI is a dataset introduced by Koreeda and Manning (2021) that frames contract review as a document-level Natural Language Inference (NLI) task. The system task is to classify if a given hypothesis is entailed by, contradicts, or is neutral to a given contract with identifying the spans that serve as supporting evidence. The dataset contains 607 annotated English Non-Disclosure Agreements (NDAs) collected from EDGAR and other publicly available resources, each annotated against a fixed set of 17 hypothesis. They proposed Span NLI BERT model as a baseline model that treats evidence identification as multi-label classification and outperform other models in both evidence identification and NLI classification, although contradiction labels remained challenging due to class imbalance. However, the dataset is limited to English NDAs, and the system relies on predefined hypotheses rather than proactive compliance checking, it lacks support for Arabic legal texts or jurisdiction-specific legal requirements such as the Saudi Labor Law.

Addressing the Arabic legal domain, Hijazi et al. (2024) introduced ArabLegalEval, a multitask benchmark dataset for evaluating Arabic legal knowledge in LLMs. Their benchmark consists of three types of task: 10,583 synthetic multiple-choice questions (MCQs) generated from Ministry of Justice and the Bureau of Experts Document in Saudi Arabia; NajizQA derived from published FAQs; and Arabic machine translations of four LegalBench tasks on consumer contracts and privacy policy (Hijazi et al., 2024). However, ArabLegalEval focused exclusively on evaluating legal comprehension through question-answering tasks rather than supporting contract review, and its only contract related data are translated English consumer agreements, leaving native Arabic employment contracts and Saudi Labor Law compliance uncovered.

## 2.2 Clause Classification and Recommendation Systems

Beyond dataset construction, several studies have focused on automating the classification and recommendation of legal clauses. Aggarwal et al. (2021) introduced ClauseRec, a clause recommendation framework that uses BERT to predict relevant clause types and BART to either retrieve or generate specific clause text for contract drafting (Aggarwal et al., 2021). They proposed CONTRACTBERT by further pretraining BERT on 250,000 legal contracts using two additional domain-specific tasks. The resulting model was then applied to the LEDGAR dataset, introduced by (Tuggener et al., 2020) and contains 12,608 clause types and 846,274 clauses from around 80,000 contracts from the U.S. Securities and Exchange Commission (SEC) filings website, for clause relevance prediction and content generation tasks.

Joshi et al. (2022) extended the CLAUSEREC framework by incorporating representations from semantically similar contracts retrieved via FAISS (Facebook AI Similarity Search) indexing, demonstrating that augmenting contract context with related contract information improves clause generation quality across 15 common clause types in the LEDGAR dataset (Joshi et al., 2022). Despite these advances, both systems proposed by (Aggarwal et al., 2021) and (Joshi et al., 2022) share fundamental drawback that limit their practical applicability; neither verifies legal compliance or jurisdictional requirements, as both rely on pattern matching from existing contract corpora rather than explicit legal reasoning. Furthermore, support is limited to English-language contracts, and both systems require an initial draft as input, making them susceptible to the “cold-start problem”, while failing to guarantee legal soundness without verification by human expert.

In a similar vein, Tewari (2024) proposed LegalPro-BERT, a fine-tuned BERT transformer architecture for classifying legal provisions and clauses in English contracts (Tewari, 2024). Although LegalPro-BERT achieved superior performance compared to previous benchmarks (micro-F1: 0.93), the research focuses exclusively on English-language contracts and U.S. regulatory frameworks, leaving a significant gap in addressing Arabic employment contract review and compliance with the Saudi Labor Law.

## 2.3 Arabic Legal NLP

While the aforementioned systems operate exclusively in English, a parallel body of work has emerged to address Arabic legal text processing. Al-Qurishi et al. (2022) built AraLegal-BERT, pre-trained from scratch on 4.5GB of manually collected Arabic legal corpora including judicial documents, legislative texts, and legal contracts, and fine-tuned and evaluated on three natural language understanding tasks: legal text classification, keyword extraction, and named entity recognition, outperforming general Arabic BERT models across all the three tasks (Al-Qurishi et al., 2022). However, AraLegal-BERT remains an understanding model and does not generate or review employment contracts for compliance with the Saudi Labor Law.

## 2.4 LLM Performance on Legal Contract Review and Generation

The incorporation of AI technologies into legal practice has created new opportunities for legal service delivery, yet research reveals a notable absence of investigations specifically examining how Gen AI and LLMs perform in identifying and analyzing legal issues in employment contracts. Martin et al. (2024) addressed this gap by evaluating and comparing six LLMs, GPT-4-1106, GPT-4-32k, GPT-3.5-turbo, Claude 2.0, Claude 2.1, and PaLM 2 text-bison, against junior lawyers and legal process outsourcers (LPOs) on two critical tasks: issue determination and issue location (Martin et al., 2024). Using ten real-world English-language procurement contracts from US and New Zealand jurisdictions with senior lawyers establishing ground truth, GPT-4-1106 achieved an F-score of 0.87 for issue determination while completing reviews in minutes at 99.97% lower cost than junior lawyers. Although the study demonstrated LLM effectiveness for general commercial contracts, it did not address employment-specific contract review or compliance with labor law regulations such as Saudi Labor Law.

Extending this line of inquiry to contract generation, Williams (2024) offered a proof-of concept case study using GPT-4 with simple consumer accessible prompts to draft entire English contracts, including a car sale contract and an employment agreement (Williams, 2024). Despite generating functional and enforceable drafts, this approach remains generic and lacks specialization for the Saudi Labor Law or jurisdiction-specific employment contract compliance.

Giampieri (2025) further examined the ability of AI tools in drafting legal contracts across different legal systems and languages, examined and evaluated how reliably ChatGPT and Gemini produced supply contracts for two jurisdictions: England and Wales versus the Republic of Italy (Giampieri, 2025). Both contracts were drafted in English, and the study found that the AI-generated contract pairs were nearly identical, disregarding jurisdiction-specific legal requirements, resulting in drafts that were incomplete or contained redundant and inapplicable clauses. The study concluded that human intervention and supervision remain necessary to address AI-generated contract shortcomings.

## 2.5 Specialized Legal AI Frameworks and Benchmarks

More recent research has shifted toward developing specialized frameworks and benchmarks for jurisdiction-specific legal AI. Wardas and Matthes (2025) released an anonymized, expert annotated benchmark for reviewing the legality and fairness of German employment contract clauses, including 1,094 clause samples annotated with a legality/fairness label (valid, unfair, or void), one of 14 clause categories, and a legal reasoning explanation for unfair or void cases (Wardas and Matthes, 2025). Annotation quality was high, with 96.4% inter-annotator agreement on legality/fairness labels and 100% on category assignment, positioning this dataset as a starting point for AI-assisted employment contract review under German law. While this work demonstrates the value of jurisdiction-specific benchmarks for employment contract review, it remains limited to German Labor Law and does not address Arabic employment contracts or The Saudi Labor Law compliance.

Recognizing that retrieval quality is a critical yet underexplored bottleneck in legal RAG systems, Pipitone and Houir Alami (2024) introduced LegalBench-RAG, the first benchmark specifically designed to evaluate the retrieval step of RAG pipelines in the legal domain (Pipitone and Houir Alami, 2024). Constructed by tracing the context used in LegalBench queries back to their original locations within a legal corpus, the benchmark comprises 6,858 human-annotated query-answer pairs spanning over 79 million characters of legal text. Their evaluation demonstrated that advanced chunking techniques, such as the Recursive Text Character Splitter (RTCS), significantly enhance retrieval performance, while general-purpose rerankers such as Cohere's model showed notable limitations in the legal domain, underscoring the need for domain-specific retrieval tools. However, LegalBench-RAG is restricted to English legal text and assumes that each query is answered by exactly one document, precluding evaluation of cross-document reasoning, a critical requirement for complex, multi-article compliance tasks such as those arising under the Saudi Labor Law.

Shaligar et al. (2024) further examined AI applications in the production and analysis of digital documents and electronic evidence in civil and criminal litigation, reviewing how NLP, computer vision, and machine learning technologies can enhance the accuracy of digital evidence analysis in judicial processes (Shaligar et al., 2024). Their findings confirm that AI can effectively identify, extract, and analyze digital evidence, improving transparency in court proceedings. However, the study still doesn’t go beyond just theory, it doesn’t actually propose or test a real AI system, or check if it meets the rules of specific laws like the Saudi Labor Law.

Raptopoulos et al. (2025) proposed PAKTON, a modular multi-agent RAG framework for question-answering over long English legal agreements, comprising three collaborative agents, the Archivist, the Researcher, and the Interrogator, that simulate legal professional workflows (Raptopoulos et al., 2025). PAKTON is model-agnostic and demonstrated state-of-the-art retrieval and classification accuracy across multiple backbone LLMs on the ContractNLI benchmark, using hybrid retrieval combining BM25, dense embeddings, and graph-aware methods.

The literature review reveals three critical gaps that motivate this research. First, despite the proliferation of legal AI systems for English contracts, no publicly available Arabic employment contract datasets exist to support training and evaluation of automated contract analysis systems. Second, while legal technology has advanced significantly in Western legal contexts, research remains limited on automating compliance verification for the Saudi Labor Law, a comprehensive regulatory framework governing millions of employment relationships. Third, despite the remarkable capabilities of LLMs in various legal tasks, their performance on Arabic legal text processing has not been systematically evaluated, particularly for specialized domains such as employment law. These gaps collectively hinder the development of practical AI solutions for Arabic-speaking legal practitioners and organizations operating under the Saudi Labor Law. Addressing these limitations not only requires the creation of benchmark datasets but also the development and rigorous evaluation of AI-powered systems specifically designed for Arabic legal compliance tasks. This research aims to bridge these gaps by introducing the first Arabic employment contract dataset “AraEmpCont” tailored to the Saudi Labor Law, developing a framework for automated contract compliance review, and systematically evaluating multiple LLM approaches for Saudi Labor Law compliance verification.

## 3. METHODOLOGY AND SYSTEM ARCHITECTURE

This section explains the methodology conducted for the proposed system and the framework phases for reviewing and analyzing the employment contract clauses, with generating report for the compliance of the clauses against the Saudi Labor Law. To reach the final workflow of the proposed system, three main phases were followed:

- **Data Collection and Preparation:** Generating an employment contract clauses dataset in accordance with the Saudi Labor Law building on real-world employment contract sources and annotated using domain experts.
- **System Development and Features:** Developing a specialized AI system for contract analysis, using fine-tuned LLMs and Retrieval-Augmented Generation (RAG).
- **System Evaluation:** Systematically assessing the model’s performance against human experts.

## 3.1 Preparation of The Saudi Labor Law Corpus

Before starting developing the proposed system, a pre-processing step was conducted to prepare the Saudi Labor Law document and converting it from its original format (.pdf) into a structured JSONL file.

The Saudi Labor Law (نظام العمل السعودي) document is the primary source of data for this research; it was issued by Royal Decree No. (M/51) dated 23/8/1426 AH (corresponding to 27/9/2005) along with its subsequent amendments (Ministry of Human Resources and Social Development, 2025). Originally, the document consisted of 245 articles organized into 16 parts. The consolidated text issued by the Ministry of Human Resources and Social Development[1] notes that, before 2024, 31 articles had been repealed (Articles 14; 149, 150, 152, 156; 210–228; 236–242) and two articles had been added (Articles 11 bis and 131 bis). The amendments approved on 6 August 2024 (Royal Decree No. M/44), effective 19 February 2025, repealed seven further articles (195, 197, 203, and 205–208) and added two new articles (79 bis and 229 bis), leaving 211 articles in force. Article 1 (the title of the law) and Article 245 (publication and entry into force) were excluded because they contain no substantive provisions, giving the 209 articles used in this research to generate the contract clauses.

To make this document compatible with LLM, we utilized Microsoft Azure Document Intelligence, a cloud-based cognitive service employing advanced optical character recognition (OCR) and NLP techniques optimized for Arabic text extraction. This service was applied to the Saudi Labor Law PDF document, resulting a structured JSONL file in which each entry represents a single article containing its official number, chapter name, and full legal text. The conversion process involved intelligent document layout analysis to extract and align three key elements for each legal article:

- Article Number: the article number as a string (e.g., "المادة 74 " / "Article 74")
- Chapter Name: the chapter the article belongs to (e.g., "الفصل الثاني: الأحكام العامة" / "Chapter two: General Provisions")
- Full Article Text: the cleaned article text as in the original document

JSONL format is a structured file widely compatible with large language models including GPT-based architectures. The generated JSONL file was then reviewed manually by a domain expert (Saudi Labor Law practitioner) against the original Saudi Labor Law document to verify the accuracy, correct residual OCR errors, and ensure consistency. The subsequent preprocessing step involved cleaning the JSONL file by removing administrative annotations (such as amendment tags, e.g., 'عدلت …' meaning 'amended…'), footnotes, duplicate entries, and unwanted data (noise). Additionally, consecutive blank lines were merged and whitespace was normalized throughout the file. Articles that became empty following the cleaning process were excluded from the final dataset. The final processed JSONL file consists of three fields, shown in Figure 1:

[1] https://www.hrsd.gov.sa/sites/default/files/2025-11/labor-law.pdf

{"رقم المادة": "45", "المادة": "عقد التأهيل والتدريب عقد يلتزم بمقتضاه صاحب العمل بتأهيل أو تدريب شخص لإعداده في مهنة معينة.", "اسم الفصل": "عقد التأهيل والتدريب مع غير العاملين لدى صاحب العمل"}
{"رقم المادة": "50", "المادة": "عقد العمل هو عقد مبرم بين صاحب عمل وعامل، يتعهد الأخير بموجبه أن يعمل تحت إدارة صاحب العمل أو إشرافه مقابل أجر.", "اسم الفصل": "عقد

Figure 1: Sample of the Saudi Labor Law

## 3.2 AraEmpCont Dataset Generation

As indicated in the literature review (Section 2), there is no publicly available Arabic dataset for employment contract clauses dedicated to verifying the compliance against the Saudi Labor Law, highlighting a significant gap in legal NLP research for the Arabic language. To address this gap, we developed an innovative dataset for Arabic employment contract clauses named “AraEmpCont”, comprising contract clause samples, both compliant and non-compliant, based on the Saudi Labor Law. The dataset was validated by domain expert practitioners specializing in the Saudi Labor Law to ensure the legal accuracy and validity of the annotated label.

The proposed dataset AraEmpCont, which contains both training (fine-tuning) and testing sets, was generated by GPT-4.1 model using a few-shot prompting approach, based on actual contract clauses derived from ten real Saudi employment contracts provided by a Saudi domain expert specializing in the Saudi Labor Law. Each clause was labeled by the expert as either compliant or non-compliant, with identifying the specific legal article violated in non-compliant cases. These labeled examples served as few-shot examples in the generation prompts, which enable the model GPT-4.1 to produce clauses that are both legally accurate and contextually appropriate.

Due to the similarity in the structure of employment contract clauses, very low temperatures produced near-duplicate outputs, while temperatures $\geq 0.7$ increased the risk of legally incorrect clauses and hallucinated citations. Preliminary runs with $T \in \{0.0 \text{ to } 0.8\}$ showed that $T = 0.3$ gave the best balance between output consistency and sufficient linguistic variation.

Two different prompt templates were used to generate the labeled clause samples for each legal article (مادة قانونية) in the Saudi Labor Law JSONL file. Each prompt template was provided to the model with specific generation instructions alongside with three few-shot examples derived from actual employment contract templates supplied by the domain expert, to ensure that the generated clauses reflected authentic Saudi employment contract language and structure. The actual employment contracts provided by the expert lawyer were merely templates and didn’t contain any client-personal data.

This dual-template approach yielded two templates that produced compliant and non-compliant clauses, which were combined and divided into a fine-tuned set and a test set (shown in Table 1).

The first template, termed the "correct prompt template," generated compliant contract clauses that adhered to the law, with each output specifying the relevant chapter name and article number to maintain traceability to the source legal provision. The prompt used to generate compliant cases is as follows:

```
# --- PROMPT TEMPLATES ---
CORRECT_TEMPLATE = """
    أنت خبير في صياغة ومراجعة عقود العمل السعودية.
    مهمتك:
    1. صِغ فقرة واقعية من عقد عمل سعودي، مستندة فقط إلى مضمون المادة القانونية
       أدناه، بحيث تكون خالية تمامًا من الثغرات القانونية أو الغموض، وصالحة
       للاستخدام الفعلي في العقود.
    2. لا تذكر رقم المادة أو نص القانون بشكل مباشر داخل نص العقد.
    3. اجعل النص واضحًا، دقيقًا، ومتماشيًا مع أفضل الممارسات القانونية في المملكة
       العربية السعودية.
          -  ركز على تحويل مضمون المادة إلى صياغة عقدية عملية.
          -  تجنب أي عبارات عامة أو تكرار للأمثلة أو التعليمات.
```

The second template, termed the "issue prompt template," complemented the first by generating non-compliant contract clauses that violated specific provisions of the Saudi Labor Law, with each output specifying the relevant chapter name, violated article number, and a detailed explanation of the specific legal violation. The prompt used to generate non-compliant clauses is as follows:

```
ISSUE_TEMPLATE = """
    أنت خبير في مراجعة عقود العمل السعودية.
    مهمتك:
    1.  اكتب مقطعًا واقعيًا من عقد عمل سعودي، بحيث يحتوي على جزء طبيعي (سليم) وجزء
       فيه مخالفة واضحة لنظام العمل، بناءً على المادة أدناه.
    2. بعد المقطع مباشرة، اكتب إجابة قانونية موجهة لصاحب العمل، تبدأ بعبارة:
       "النقطة القانونية مخالفة للمادة {رقم_المادة} من نظام العمل بسبب ..."
       ثم وضّح السبب باختصار وبدقة.
          -  لا تذكر رقم المادة أو نص القانون داخل مقطع العقد نفسه.
          -  اجعل العقد واقعيًا، وركّز المخالفة على مضمون المادة المعطاة.
          -  يجب أن تكون صياغتك واضحة ودقيقة وقابلة للاستخدام المباشر في نموذج
             تدقيق العقود.
          -  يجب عليك دائمًا كتابة جملة 'النقطة المخالفة:' بعد نص العقد.
```

To ensure that the proposed system performance is tested on valid and accurate data, the generated test set was reviewed by a domain expert practitioner, then verified by a senior lawyer specializing in Saudi Labor Law; which make the test set a gold-standard benchmark for evaluating the proposed system’s performance. The review process conducted by the experts is to confirm that the clauses classified as "compliant" are indeed legally valid under the Saudi Labor Law and the clauses classified as "non-compliant" include explanations of violations and references to legal articles. This intense verification process, conducted by two experts, ensures the reliability of the test set as an authoritative benchmark for evaluating automated systems designed for Saudi Labor Law compliance.

Each clause sample in both the fine-tuning and test datasets was labeled as either compliant (النقطةالقانونية صحيحة/ "The legal point is correct") or non-compliant (النقطة القانونية مخالفة مع ذكر المخالفة / "The legal point is non-compliant with identification of the violation”). The fine-tuning dataset comprises 627 annotated clause samples, while the test set comprises 250 samples (reduced to 227 after expert review; Section 3.2.3). The 250 candidate clauses were balanced (125 compliant, 125 non-compliant). After expert review, the final test set contains 114 compliant and 113 non-compliant clauses. The input-output structure for each category is as follows:

- Compliant Clauses: The user message contains a standalone Arabic contract clause that is legally compliant with a specific Saudi Labor Law article. The corresponding assistant response consists solely of the fixed phrase "النقطة القانونية صحيحة" ("The legal point is correct"), enforcing a strictly constrained output format to enable reliable automated evaluation, as illustrated in Figure 2.

```
{"messages": [
    {"role": "user",
      "content": " اتفق الطرفان على أن أجر البحار
يُصرف كاملًا عن مدة الرحلة البحرية المحددة بالعقد،
ولا يؤثر اختصار مسار الرحلة على استحقاقه."
    },
    {"role": "assistant",
      "content": "النقطة القانونية صحيحة"} ] }
```

Figure 2: Compliant clause sample

- Non-Compliant Clauses: The user message contains a realistic Arabic contract clause that deliberately violates a specific Saudi Labor Law article. The assistant response begins with the fixed phrase " النقطة القانونية مخالفة للمادة {رقم} من نظام العمل بسبب ..." ("The legal point violates Article {number} of the Labor Law because..."), followed by a concise and legally precise explanation of the violation grounded in the substance of the relevant article (e.g., "النقطة القانونية مخالفة للمادة 77..."), as demonstrated in Figure 3.

```
{"messages": [
    {"role": "user",
      "content": " يلتزم الطرف الأول (صاحب العمل) بدفع جميع
مستحقات الطرف الثاني (العامل) عند انتهاء العلاقة التعاقدية
خلال مدة أقصاها ثلاثين يومًا من تاريخ انتهاء الخدمة. وفي
حال إنهاء العقد من قبل العامل، يتم دفع مستحقاته خلال
شهر من تاريخ الإنهاء. ويحق للطرف الأول حسم أي ديون
مستحقة له من المبالغ المستحقة للعامل."},
    {"role": "assistant",
      "content": " النقطة القانونية مخالفة للمادة 88 من نظام
العمل بسبب تجاوز المدة النظامية المحددة لتصفية حقوق
العامل بعد انتهاء الخدمة، حيث يجب دفع الأجور وتصفية
الحقوق خلال أسبوع من انتهاء العلاقة إذا أنهى صاحب العمل
العقد، وخلال أسبوعين إذا أنهى العامل العقد، وليس خلال
ثلاثين يومًا كما ورد في العقد."} ] }
```

Figure 3: Non-compliant clause sample

### *3.2.1 AraEmpCont Training Set (Fine-tuning dataset)*

The training (fine-tuning) dataset is the core component of the AraEmpCont benchmark which consists of 627 annotated clause samples distributed as 418 compliant (66.7%) and 209 non-compliant (33.3%) clauses that cover all the applicable articles of the Saudi Labor Law. Unlike the test set, the training set wasn’t expert reviewed. The training set is approximately 2.8 times larger than the final reviewed test set (627 vs. 227), which provides the model with sufficient diversity of examples to learn robust compliance patterns. The dataset is converted to JSON file, where each record consists of two fields:

- User role → a standalone Arabic contract clause, with explicit article references removed to prevent label leakage during inference.
- Assistant role → a gold-standard legal verdict comes from the generation template and expert review for the test set that formatted according to strict compliance templates (demonstrated in Figures 2 and 3):
  - Compliant: "النقطة القانونية صحيحة" ("The legal point is correct")
  - Non-compliant: "النقطة القانونية مخالفة للمادة {رقم} من نظام العمل بسبب …" ("The legal point violates Article {number} of the Labor Law because...")

This dataset is used to train the model and specifically adapt its weights for the task of reviewing compliance in Arabic employment contract against the Saudi Labor Law. The fine-tuning dataset directly shapes model behavior, which enable the proposed system to identify compliance issues within contract clauses, generate legally structured responses aligned with the Saudi legal practice, and accurately apply and cite the relevant articles from the Saudi Labor Law.

### *3.2.2 AraEmpCont Testing Set*

The testing set constitutes the second component of the AraEmpCont benchmark dataset, validated and corrected by the Saudi Labor Law experts. All the synthetic clauses were filtered through a validation process before inclusion in the final evaluation set. Each clause was reviewed by a domain expert to ensure the validity of clause text, its legally mapped, and all labels were consistent and legally accurate. All the clauses that have unclear language, weak rationale, or misaligned article mapping were either corrected or removed.

The domain expert was provided with an Excel sheet containing the following fields: Case, Corrected Case, Labor Law Content, Chapter Name, Reviewer Comments, Ground Truth Answer, Reviewer Decision after Edit, Labor Law Number, and Reviewer Decision. The reviewer determined whether each case should Pass (correct and retained), Needs Revision (requires modification but retained after correction), Not Needed (article inapplicable to employment contracts, excluded), Fail (poor quality, excluded), or Corrected (corrected by the expert). These decisions were verified through consultation with a senior labor law practitioner.

To ensure traceability, each case was linked back to its article number and chapter. Figure 4 presents a sample of the Excel file provided to the domain expert. Each row corresponds to a single candidate clause paired with its human evaluation record as follows:

- **Case**: the original generated clause text in Arabic, without embedded article number reference.
- **Corrected Case**: reviewer-edited version incorporating textual refinements (e.g., grammar, clarity, alignment with article intent).
- **labor law content**: the reference Saudi Labor Law article text grounding the case.
- **chapter_name**: the chapter of the Saudi Labor Law from which the article was derived (e.g., "الأجور" / “Wages”).
- **Reviewer Comments**: documenting issues, ambiguities, or justifications for edits written by the experts.
- **Ground Truth Answer**: the gold-standard compliance verdict (“النقطة القانونية صحيحة” or “النقطة القانونية مخالفة للمادة …”).
- **Reviewer Decision after Edit**: final decision after revision (Pass, Corrected, Needs Revision, Not Needed, or Fail).
- **Labor Law Number**: the official article number (numeric).
- **Reviewer Decision**: the final adjudicated outcome (Pass = retained, Fail = excluded) following consultations with a senior labor law practitioner.

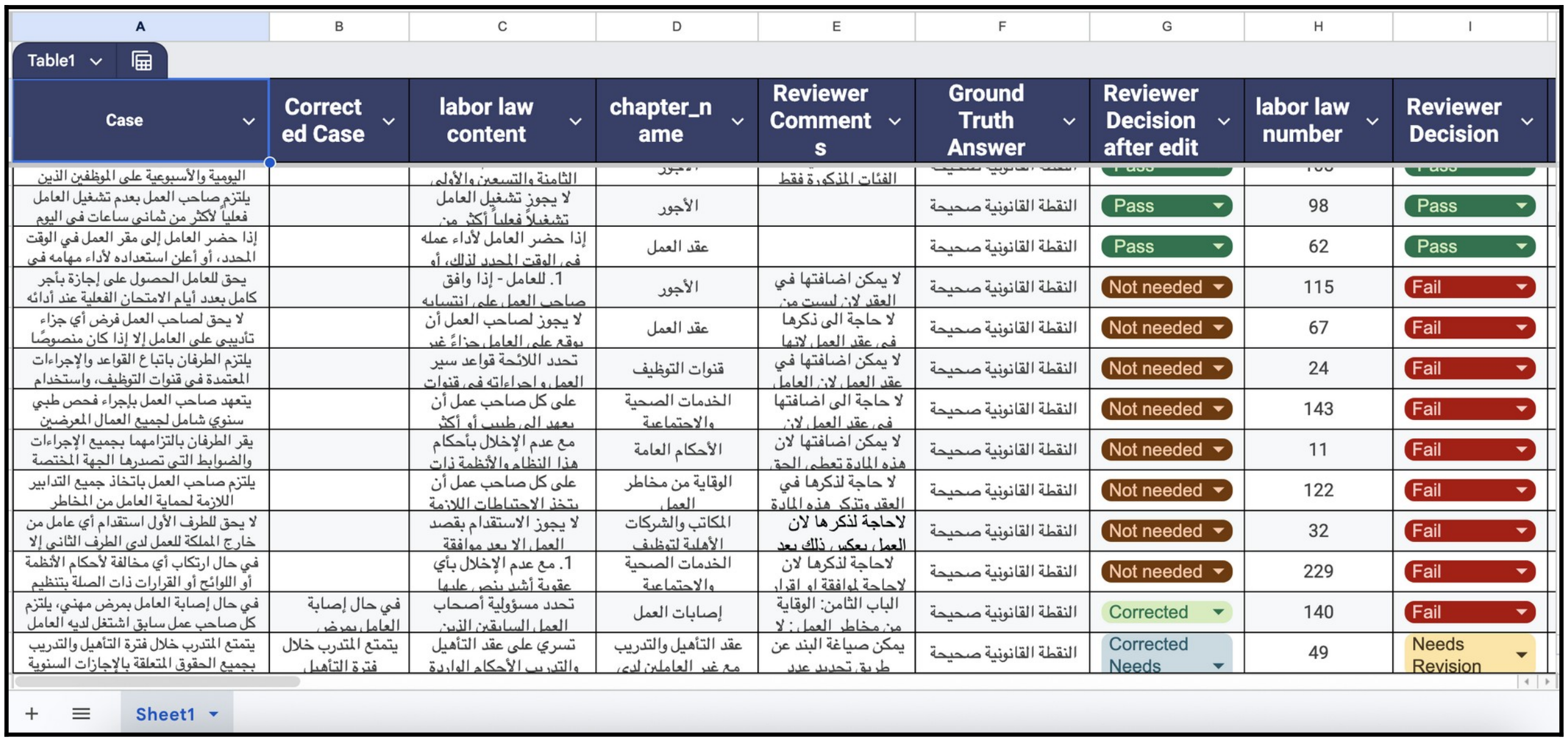

Table1

| A | B | C | D | E | F | G | H | I |
|---|---|---|---|---|---|---|---|---|
| **Case** | **Corrected Case** | **labor law content** | **chapter_name** | **Reviewer Comments** | **Ground Truth Answer** | **Reviewer Decision after edit** | **labor law number** | **Reviewer Decision** |
| اليومية والأسبوعية على الموظفين الذين | | الثامنة والتسعين والأولى | الأجور | الفئات المذكورة فقط | النقطة القانونية صحيحة | Pass | [illegible] | Pass |
| يلتزم صاحب العمل بعدم تشغيل العامل فعلياً لأكثر من ثماني ساعات في اليوم | | لا يجوز تشغيل العامل تشغيلاً فعلياً أكثر من | الأجور | | النقطة القانونية صحيحة | Pass | 98 | Pass |
| إذا حضر العامل إلى مقر العمل في الوقت المحدد، أو أعلن استعداده لأداء مهامه في | | إذا حضر العامل لأداء عمله في الوقت المحدد لذلك، أو | عقد العمل | | النقطة القانونية صحيحة | Pass | 62 | Pass |
| يحق للعامل الحصول على إجازة بأجر كامل بعدد أيام الامتحان الفعلية عند أدائه | | 1. للعامل - إذا وافق صاحب العمل على انتسابه | الأجور | لا يمكن اضافتها في العقد لان ليست من | النقطة القانونية صحيحة | Not needed | 115 | Fail |
| لا يحق لصاحب العمل فرض أي جزاء تأديبي على العامل إلا إذا كان منصوصًا | | لا يجوز لصاحب العمل أن يوقع على العامل جزاءً غير | عقد العمل | لا حاجة الى ذكرها في عقد العمل لانها | النقطة القانونية صحيحة | Not needed | 67 | Fail |
| يلتزم الطرفان باتباع القواعد والإجراءات المعتمدة في قنوات التوظيف، واستخدام | | تحدد اللائحة قواعد سير العمل و إجراءاته في قنوات | قنوات التوظيف | لا يمكن اضافتها في عقد العمل لان العامل | النقطة القانونية صحيحة | Not needed | 24 | Fail |
| يتعهد صاحب العمل بإجراء فحص طبي سنوي شامل لجميع العمال المعرضين | | على كل صاحب عمل أن يعهد إلى طبيب أو أكثر | الخدمات الصحية والاجتماعية | لا حاجة الى اضافتها في عقد العمل لان | النقطة القانونية صحيحة | Not needed | 143 | Fail |
| يقر الطرفان بالتزامهما بجميع الإجراءات والضوابط التي تصدرها الجهة المختصة | | مع عدم الإخلال بأحكام هذا النظام والأنظمة ذات | الأحكام العامة | لا يمكن اضافتها لان هذه المادة تعطي الحق | النقطة القانونية صحيحة | Not needed | 11 | Fail |
| يلتزم صاحب العمل باتخاذ جميع التدابير اللازمة لحماية العامل من المخاطر | | على كل صاحب عمل أن يتخذ الاحتياطات اللازمة | الوقاية من مخاطر العمل | لا حاجة لذكرها في العقد وتذكر هذه المادة | النقطة القانونية صحيحة | Not needed | 122 | Fail |
| لا يحق للطرف الأول استقدام أي عامل من خارج المملكة للعمل لدى الطرف الثاني إلا | | لا يجوز الاستقدام بقصد العمل إلا بعد موافقة | المكاتب والشركات الأهلية لتوظيف | لاحاجة لذكرها لان العمل يعكس ذلك بعد | النقطة القانونية صحيحة | Not needed | 32 | Fail |
| في حال ارتكاب أي مخالفة لأحكام الأنظمة أو اللوائح أو القرارات ذات الصلة بتنظيم | | 1. مع عدم الإخلال بأي عقوبة أشد ينص عليها | الخدمات الصحية والاجتماعية | لاحاجة لذكرها لان لاحاجة لموافقة او اقرار | النقطة القانونية صحيحة | Not needed | 229 | Fail |
| في حال إصابة العامل بمرض مهني، يلتزم كل صاحب عمل سابق اشتغل لديه العامل | في حال إصابة العامل بمرض | تحدد مسؤولية أصحاب العمل السابقين الذين | إصابات العمل | الباب الثامن: الوقاية من مخاطر العمل : لا | النقطة القانونية صحيحة | Corrected | 140 | Fail |
| يتمتع المتدرب خلال فترة التأهيل والتدريب بجميع الحقوق المتعلقة بالإجازات السنوية | يتمتع المتدرب خلال فترة التأهيل | تسري على عقد التأهيل والتدريب الأحكام الواردة | عقد التأهيل والتدريب مع غير العاملين لدى | يمكن صياغة البند عن طريق تحديد عدد | النقطة القانونية صحيحة | Corrected Needs | 49 | Needs Revision |

Sheet1

Figure 4: Sample of the excel file provided to the domain experts

After completing the reviewing process, 227 of the 250 candidate clauses were retained, with 23 cases excluded due to ambiguity, weak formulation, or non-alignment with the relevant legal articles. These 227 validated clauses form the gold-standard core for the downstream tasks evaluation and serve as benchmark for evaluating legal compliance detection in Arabic employment contract clauses under the Saudi Labor Law.

The test set is converted to JSON file where each record follows the same two-turn dialogue structure as the fine-tuning dataset. The final test set comprises 227 gold-standard clauses (114 compliant and 113 non-compliant), serving as the cornerstone evaluation resource for evaluating the performance of the proposed system in the different approaches. Table 1 demonstrates the distribution of AraEmpCont dataset.

Table 1: Class Distribution of AraEmpCont dataset

| Component | Total | Compliant | Non-compliant |
|---|---|---|---|
| Fine-tuning set | 627 | 418 | 209 |
| Test set | 227 | 114 | 113 |
| Total | 854 | 532 | 322 |

### *3.2.3 Test Set Validation and Annotation Quality*

To ensure the reliability and legal validity of the AraEmpCont test benchmark, all 250 candidate clauses were reviewed by two domain experts. First, a domain expert practitioner reviewed the clauses, then a senior expert specializing in Saudi Labor Law re-reviewed the practitioner decisions. The two reviewers achieved 93.6% raw agreement on re-review disposition (234/250 cases). The 16 disagreements (6.4%) were confined to two systematic boundary patterns: five cases where the practitioner assigned Not Needed but the senior expert determined Needs Revision, reflecting a difference in article applicability assessment; and eleven cases where the practitioner assigned Corrected but the senior expert assigned Fail, indicating the application of a stricter quality threshold by the more experienced reviewer. All the disagreement clauses were resolved through senior expert adjudication, whose final decisions constitute the ground truth labels. After finishing this process, 23 clauses were excluded (11 compliant and 12 non-compliant), yielding the final AraEmpCont test set of 227 clauses (114 compliant and 113 non-compliant).

## 3.3 System Development and Features

This section describes the architecture of the proposed system and the methodology followed through developing the system which comprises four key components: structured data reformatting and preprocessing, fine-tuning of GPT models on Saudi Labor Law contract pairs, Retrieval-Augmented Generation (RAG) infrastructure, and a hybrid pipeline combining fine-tuning and retrieval for automated Arabic employment contract compliance review.

### *3.3.1 Fine-Tuning Configuration*

Two models were fine-tuned through the OpenAI fine-tuning API: GPT-4.1 (snapshot gpt-4.1-2025-04-14) and GPT-4.1-mini (snapshot gpt-4.1-mini-2025-04-14). Both used the same training set of 627 clause–verdict pairs. Each example is a user message containing a contract clause, paired with an assistant response in the constrained verdict format described in Sections 3.2 and 3.2.1. A separate set of 119 examples, with no overlap with the training data, was used for validation during training. Model performance was then evaluated on a held-out test set of 227 clauses, which was used in neither training nor validation.

### *3.3.2 Experimental Model Configurations*

To identify the optimal model configuration for the proposed system, four distinct approaches were systematically developed and evaluated: (1) Approach A: Baseline Configuration, (2) Approach B: Fine-tuned model Configuration, (3) Approach C: RAG Configuration, and (4) Approach D: Hybrid Configuration. Each approach was evaluated using the gold-standard AraEmpCont test set to determine its effectiveness for legal compliance detection.

**Approach A: Baseline Configuration**

In this approach, seven general-purpose GPT models, GPT-3.5-turbo, GPT-4.1-mini, GPT-4.1, GPT-4o, GPT-5-mini, GPT-5-nano, and o4-mini, were examined and evaluated on a contract compliance classification task, without domain adaptation by fine-tuning the models or using RAG for retrieving. This approach aims to assess the capabilities of the inherent legal reasoning of these models and use them to establish a baseline for measuring their performance against using fine-tuning and RAG in other approaches.

The workflow begins with using the model GPT-4o to segment the uploaded employment contract into individual legal clauses using the prompt: "قسم نص العقد إلى بنود قانونية كل بند بسطر"

("Segment the contract into legal clauses, each clause on a separate line").

Each clause is then submitted directly to the baseline model using Zero-shot strategy prompting. Zero-shot strategy: the model receives each clause without any prior examples, relying entirely on its pre-existing general knowledge to classify the clause as compliant or non-compliant against the Saudi Labor Law.

The models in this approach rely entirely on parametric knowledge acquired during pre-training without using any retrieval mechanism. Once all clauses are analyzed, GPT-4o is used to generate a three-part compliance summary report covering: (1) a general contract overview, (2) contractual strengths, and (3) improvement points with actionable recommendations.

**Approach B: Fine-tuned Configuration**

This approach employs AraEmpCont fine-tuning dataset (627 annotated samples) to fine-tune two GPT models, GPT-4.1 (gpt-4.1-2025-04-14) and GPT-4.1-mini (gpt-4.1-mini-2025-04-14) to adapt their weights to the specialized task of Arabic employment contract compliance review under the Saudi Labor Law.

The workflow begins with structuring the data by reformatting each contract clause and its corresponding gold-standard verdict from the AraEmpCont fine-tuning dataset as message-based training pairs in JSONL format following the current OpenAI fine-tuning structure:

```
{"messages": [
{"role": "user", "content": "<CLAUSE>"},
{"role": "assistant", "content": "<verdict>"}
]}
```

This structured format enables the model to learn the mapping between a given clause and its correct legal verdict. The 627 annotated training pairs were uploaded to the OpenAI platform via the API, then each model (GPT-4.1 and GPT-4.1-mini) was fine-tuned separately, to compare their performance under identical conditions. During fine-tuning phase, different key training indicators, validation accuracy, training loss, and signs of overfitting, were monitored.

At inference time, temperature was set to 0 and the pipeline follows the same structure as Approach A. GPT-4o first segments the uploaded contract into individual legal clauses, then each clause is submitted to the fine-tuned model (ft-GPT-4.1 or ft-GPT-4.1-mini) using a two-message prompt comprising the full contract text and the individual clause under review:

```
System: ANALYZE_CHUNK_PROMPT
User:
"==== نص العقد كامل ==== :
{full contract text}
==== بنود العقد ==== :
{current clause}"
```

The fine-tuned model generates a compliance verdict in the constrained output format:

- Compliant: "النقطة القانونية صحيحة"
- Non-compliant: "النقطة القانونية مخالفة للمادة {رقم} من نظام العمل بسبب..."

Once all clauses are analyzed and validated, GPT-4o generates a three-part compliance summary report. This approach evaluates the extent to which fine-tuning the models on the Saudi

Labor Law contract clauses improves classification accuracy over the general-purpose baseline, without relying on external retrieval mechanisms.

## Approach C: RAG-augmented with GPT Models

This approach combines each GPT model with a RAG pipeline, linking compliance assessments to approved articles of the Saudi Labor Law during the inference time, without domain-specific fine-tuning. RAG system combines information retrieval with generative models, significantly enhancing the quality and accuracy of responses in various applications (Genesis and Keane, 2025).

For each contract clause, a retrieval module searches a vector index Facebook AI Similarity Search (FAISS), built from 209 Saudi Labor Law articles and returns the five articles most semantically similar to the clause with k=5. Each retrieved article is formatted with its article number (رقم_المادة), article text (المادة), and chapter name (اسم_الفصل)). The clause and the retrieved articles are then combined in a prompt consisting of two messages:

```
System: ANALYZE_CHUNK_PROMPT_RAG
User:
"==== بنود العقد ====
{clause}
==== نصوص نظام العمل ذات الصلة ====
المادة {number} ({chapter}):
{article text}
..."
```

The system prompt instructs the model to act as a Saudi Labor Law consultant and to return its verdict in a constrained format: “النقطة القانونية صحيحة” for a compliant clause, or “النقطة القانونية مخالفة للمادة {رقم} ...” followed by the reason for a non-compliant clause. Unlike Approach D, Approach C uses plain top-5 cosine retrieval, with no MMR, no self-critique and no reformulation cycles.

Seven base models were evaluated in this configuration: GPT-3.5-turbo, GPT-4.1-mini, GPT-4.1, GPT-4o, GPT-5-mini, GPT-5-nano, and o4-mini. GPT-3.5-turbo and the GPT-4 family used a temperature of 0; o4-mini and the GPT-5 models were run with their default settings, as they do not accept a temperature parameter. In the evaluation, each model was applied to the 227 clauses of the test set, which were provided already segmented. In the deployed system, the uploaded contract is first segmented into clauses by GPT-4o, as in Approaches A and B.

### *Retrieval Infrastructure: FAISS-Based Vector Indexing*

Facebook AI Similarity Search (FAISS) is a vector-based retrieval infrastructure that provides efficient similarity search over large collections of dense vectors (Johnson et al., 2021). FAISS offers high performance capabilities for similarity search across large-scale dense vector representations, essential for grounding language model responses in authoritative legal text. Each of the 209 Saudi Labor Law articles was processed and converted into vector representations (embeddings) using OpenAI's text-embedding-3-large model and then indexed in FAISS to create a searchable legal knowledge base. During the evaluation phase, the RAG system queries the FAISS index to identify the five articles most semantically similar for each contract clause; these articles are then incorporated into the prompt and sent to the GPT model for compliance assessment.

**Approach D: Hybrid (Fine-tuned GPT + RAG)**

This approach combines the fine-tuned models used in Approach B with the RAG system, while integrating a self verification step (self-critique) using GPT-4o-mini; this configuration is the most comprehensive among the evaluated options. The self-critique step is used to validate each RAG-generated verdict against the retrieved legal articles, to prevent hallucinations and ensure legally accurate compliance assessments. The workflow extends the Approaches B and C with using the fine-tuned model from Approach B (ft-GPT4.1 or ft-GPT4.1-mini) to generate the compliance verdict using the retrieved articles, and then validate that verdict by GPT-4o-mini.

The workflow starts with GPT-4o segmenting the uploaded contract into individual legal clauses. For each clause, the FAISS retrieval module performs a search based on Maximum Marginal Relevance (MMR), using settings (k=5, fetch_k=32) with cosine similarity as an alternative, to retrieve the top five most relevant Saudi Labor Law articles. MMR search was selected to strike a balance between relevance and diversity while avoiding the retrieval of redundant articles. Each retrieved article is formatted to include the article number (رقم المادة) and chapter name (اسم الفصل) to maintain full information traceability.

The top five retrieved articles and the clause text, from the uploaded contract, are combined in a structured two-section prompt and submitted to the fine-tuned GPT-4.1 for initial compliance verdict generation:

```
System: ANALYZE_CHUNK_PROMPT
User:
"==== نص العقد كامل ==== :
{full contract text}
==== البند محل المراجعة ==== :
{current clause}
==== نصوص النظام ذات الصلة (من الاسترجاع) ====
المادة {number} ({chapter}):
{article text} ..."
```

The fine-tuned model generates a compliance verdict in the constrained output format:

- Compliant: "النقطة القانونية صحيحة"
- Non-compliant: "النقطة القانونية مخالفة للمادة {رقم} من نظام العمل بسبب...".

The initial verdict and the retrieved articles are passed to GPT-4o-mini using the following self-critique prompt:

```
SELF_CRITIQUE_VERDICT_PROMPT = (
"أنت مراجع قانوني. تحقق من تطابق الحكم مع المواد المسترجعة. إن وجدت
تناقضًا، صحّح الحكم بإيجاز.\n"
```

```
"أخرج JSON بالمفاتيح: is_consistent, notes (list), revised (string)."
"[المواد]\n{context}\n\n"
"[الحكم]\n{verdict}\n")
```

("You are a legal reviewer. Verify that the verdict is consistent with the retrieved articles. If a contradiction exists, briefly correct the verdict. Output JSON with keys: is_consistent, notes (list), revised (string).").

GPT-4o-mini reads both the initial verdict and the retrieved legal articles and determines whether they are consistent. The self-critique returns a structured JSON response with three fields:

- `is_consistent:` boolean indicating whether the verdict aligns with the retrieved articles
- `notes:` a list of identified contradictions or observations
- `revised:` a corrected verdict if inconsistency is detected.

If is_consistent is `true`, the original verdict is retained as the final output and the pipeline proceeds immediately to the next clause without additional retrieval cycles. If is_consistent is `false`, the contract clause is reformulated by GPT-4o and the steps are repeated for up to three cycles. If is_consistent is still false, GPT-4o-mini directly provides the corrected verdict in the revised field in a single pass, which immediately replaces the original verdict. If the JSON response cannot be parsed due to a formatting error, the original verdict is retained as a fallback.

Once all clauses have been processed and validated, GPT-4o aggregates the non-compliant clause verdicts into a three-part compliance summary report covering: (1) a general contract overview and overall compliance status, (2) contractual strengths and legally sound provisions, and (3) improvement points identifying specific violations with actionable recommendations.

The final output is a structured JSON object containing the compliance summary and per-clause details including the validated verdict, original clause text, and referenced Saudi Labor Law article numbers.

As discussed in subsection 3.3.2, four different model configurations were evaluated to develop the final proposed system. Different experiments were conducted among the four approaches using six evaluation metrics, the proposed system (Hybrid configuration) combining a Fine-tuned GPT model with RAG (Approach D) achieved the highest performance (Section 5). Figure 5 illustrates the complete workflow of the proposed system based on Approach D incorporating multiple mechanisms such as data preparation, model development, evaluation, and development, which ensure the proposed system is accurate, reliable, and scalable, as well as capable of being refined for practical application within the context of the Saudi Labor Law.

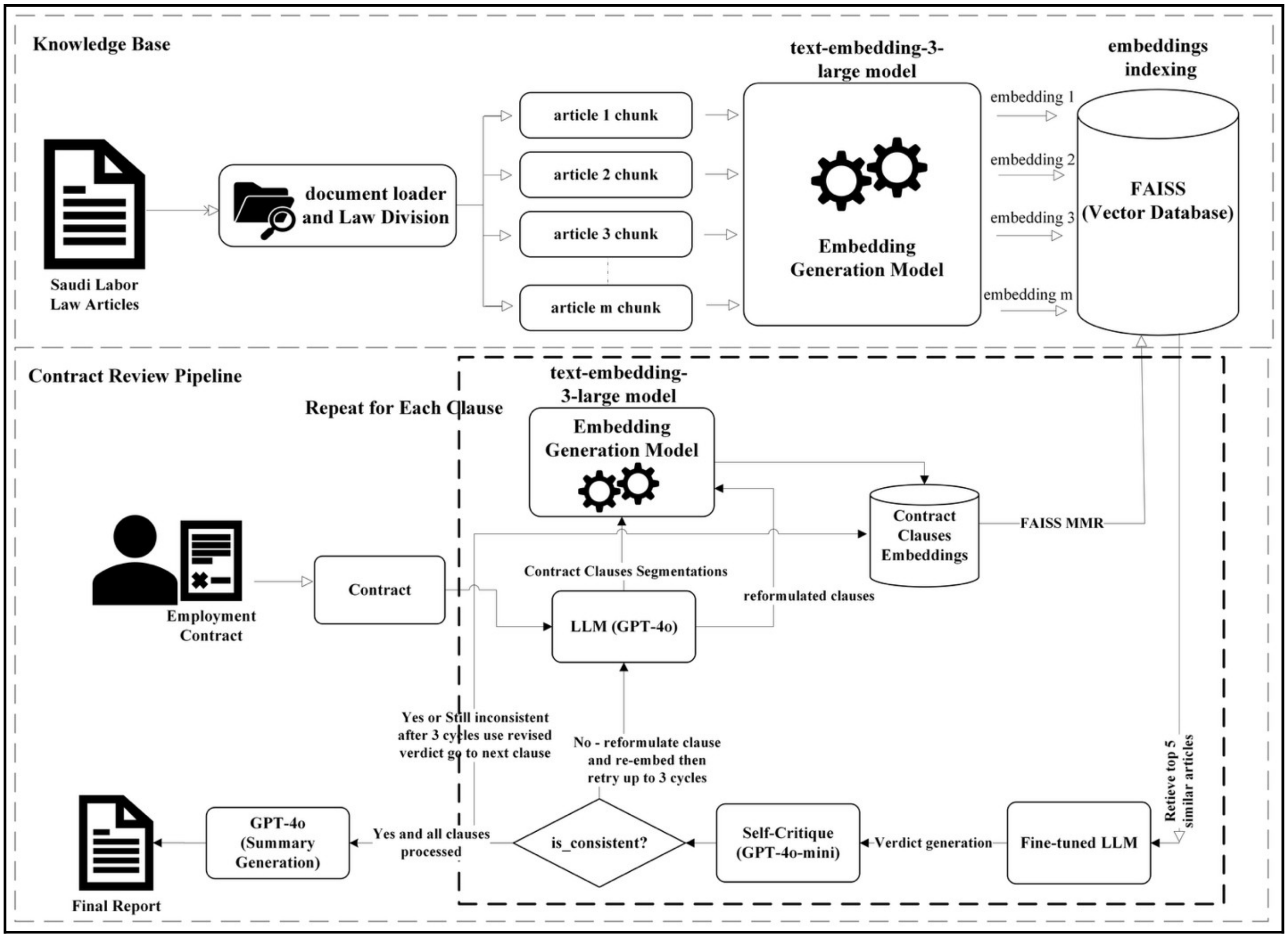

Figure 5: Proposed system framework Hybrid Configuration using RAG + Fine-tuned Model (Approach D)

### *3.3.3 Structured LLM Pipelines and Context Preservation*

Dealing and managing long, complex legal documents, such as Arabic employment contracts, requires a structured approach to avoid issues related to token limit and loss of context, which prevent the processing of the entire contracts in a single pass (Davenport, 2025). These challenges are particularly acute in Arabic legal documents, where morphological complexity and specialized terminologies make it difficult to maintain contextual coherence throughout long texts. To overcome these limitations, we employed a structured pipeline that prioritizes individual clauses and maintains explicit awareness of metadata throughout the contract review process. This approach addresses three main challenges:

1. Contextual Stability: maintaining a specific level of detail regarding individual clauses ensures that the model’s processing pipeline remains aligned with the articles and chapters of the Saudi Labor Law. This mechanism guarantees that compliance assessments are grounded in the appropriate legal framework, thereby preventing contextual drift and avoiding the conflation of unrelated contractual obligations.
2. Enhancing Traceability: each decision related to the compliance of the verdict can be traced back to the specific legal articles retrieved. The processing mechanism records the articles of the Saudi Labor Law that were referenced during the evaluation of each clause, thereby establish an audit record that supports legal position and enables human verification.

3. Hallucination Mitigation: injecting retrieved article text and explicit article number into the prompt context helps the pipeline constrains the model's reasoning to authoritative legal sources rather than potentially outdated parametric knowledge. This is especially critical for Arabic legal text, where morphological complexity and domain-specific terminology can lead to misinterpretation.

### ***Document Segmentation and Arabic Text Preprocessing***

The clause segmentation process decomposes contracts into atomic legal units using the instruction:

"قسم نص العقد إلى بنود قانونية كل بند بسطر"

("Segment the contract text into legal clauses, each clause on a separate line").

This clause-level segmentation maintains focus on individual provisions, which produce cleaner compliance verdicts while reducing cross-contamination between unrelated obligations.

Due to special characteristics of Arabic words, Arabic employment contracts present unique segmentation challenges due to their stacked verbal constructions (يحق/يلتزم لا/ يجوز/يتحمل – is entitled/ is obligated/is not permitted/bears responsibility) that can merge multiple obligations if simplistically segmented. To address this challenge, the system employs a hybrid approach which combines the rule-based preprocessing with the LLM-based refinement. Rule-based segmenters divide the text into legal triggers, Arabic bullets points, and semicolons before LLM refinement. For clauses that contain cross-references (e.g., "وفق المادة المذكورة أعلاه" / "according to the article mentioned above"), overlapping sliding windows of 10-20% overlap ensure boundary references remain interpretable.

Normalization of the Arabic text was applied to ensure consistent processing, which includes: removal of tatweel (ـ), an extension of a decorative character that causes identical words to be treated as distinct tokens (e.g., "نظام" vs. "نظـــام"); the removal of diacritical marks (e.g., "كتب" → "كَتَبَ"), which are generally omitted in contemporary Arabic legal documents; normalization of Eastern Arabic-Indic numerals (٠-٩) to Western numerals (0-9); and standardization of spacing for consistent tokenization.

### ***Legal Knowledge Retrieval and Metadata Injection***

Following the segmentation phase, the RAG component retrieves relevant legal provisions from the Saudi Labor Law corpus indexed in FAISS and injects the structured metadata into the evaluation context. For each clause, the system retrieves the top five most relevant articles and integrates three metadata components: article number (رقم المادة), chapter name (اسم الفصل), and article text (نص المادة). Explicit article numbers and chapter names (e.g., "المادة 175 (العمل البحري)" / "Article 175 (Maritime Employment)") serve as reference points that prevent article deviation and guide the model toward the appropriate legal domain.

The system incorporates several reliability enhancements including: pre-filtering of lexicon using domain-specific keywords reduces false citations for near-number (e.g., Article 175 vs. 176); reranking of retrieved candidates reduces irrelevant results; and primary article identifiers enable post-processing validation to detect hallucinated article numbers.

To prevent overconfident errors when retrieval quality is insufficient, the system applies a similarity threshold. If no retrieved article exceeds a cosine similarity of ($\cos \geq 0.35$), the system returns the following response instead of generating an unreliable answer:

"إن لم تجد مادة داعمة بوضوح، أعد: 'غير واضح نظامًا – يلزم مراجعة بشرية'"

("If no clearly supporting article is found, return: 'Not clear under the law — human review required'").

### *Compliance Assessment and Output Formatting*

The pipeline enforces constrained output formats to ensure consistency and parseability:

- Compliant clauses: "النقطة القانونية صحيحة" ("The legal point is correct")
- Non-compliant clauses: "النقطة القانونية مخالفة للمادة <رقم> ... <السبب المختصر>" ("The legal point violates Article <number>... <brief reason>")

The system validates outputs against a JSON schema specifying required fields (*clause_id*, *verdict*, *article*, *chapter*, *reason*, *confidence*), as shown in Figure 6, and automatically re-prompts if validation fails ("format-fix loop").

```
{ "clause_id": "<uuid>",
  "verdict":  صحيحة|مخالفة",
  "article": "175|—",
  "chapter": "العمل البحري|—",
  "reason": "≤ 2 جمل",
   confidence": 0.0}
```

Figure 6: structured outputs using JSONL schema

The prompting strategy employs a hidden scratchpad approach to balance reasoning depth with output conciseness:

"يمكنك التفكير داخليًا، لكن أعد المخرجات بالصيغة المحددة فقط" ("You may think internally but return outputs in the specified format only").

Negative instructions prevent hallucination: "لا تذكر مواد غير معروضة في سياق الاسترجاع. إن لم توجد مادة داعمة، استخدم 'غير واضح نظامًا'" ("Do not mention articles not in the retrieval context. If no supporting article exists, use 'Not clear under the law'").

### *Contract-Level Synthesis and Reporting*

At the contract level in Approach D, the system aggregates clause-level verdicts into a comprehensive compliance report. Violations are grouped by legal domain

(wages/women/minors/maritime/ disciplinary/safety) and weighted by severity into three categories:

- Critical (حرجة الآن): statutory violations with immediate legal consequences.
- Amendment Required (تعديل مطلوب): procedural non-compliance requiring correction.
- Optional Improvements (تحسينات اختيارية): best-practice recommendations.

Each summary item includes explicit tracebacks linking clause IDs to specific Saudi Labor Law articles, enabling quantitative audits, comparative studies across contract types, and efficient human review. The contract summary follows a strict template:

"أبرز المخالفات (حتى 5)، كل سطر: {المادة}: {عنوان المخالفة} – {إصلاح مقترح ≤ 12 كلمة}" ("Top violations (up to 5), each line: {Article}: {Violation title} – {Proposed fix ≤ 12 words}")

### ***Computational Efficiency Strategies***

To manage latency and minimize API costs while maintaining context quality, the pipeline employs several efficiency strategies:

- Batch Retrieval Caching: stores results for similar clauses (e.g., all maritime employment provisions), avoiding redundant FAISS queries.
- Adaptive k-Scheduling: begins with $k=5$ retrieved articles; if no satisfactory answer is found, the RAG system reformulates the query and repeats the cycle up to three times, retrieving up to 15 articles total (5 per cycle).
- Context Aggregation: for standard contexts ($k \leq 5$), the "stuff" strategy combines all retrieved articles into a single prompt; for larger contexts, map-reduce methods limit token usage at the cost of additional API calls.
- Clause Deduplication: uses normalized clause hashes to detect near-duplicate provisions across contracts, preventing redundant analysis in contract portfolios.

This structured pipeline forms the foundation for all experimental evaluations in Section 4, where Baseline (A), Fine-Tuning (B), RAG (C), and Hybrid (D) configurations are evaluated using six metrics: Exact Match, BLEU Score, Semantic Similarity, Factual Correctness, Answer Accuracy, and Answer Relevancy.

### *3.3.4 System Output*

The system outputs a structured JSON object containing the compliance summary and per-clause details including the compliance verdict, original clause text, and referenced Saudi Labor Law article numbers, as illustrated in Figures 7 and 8.

Results are presented through two interface views (shown in Figures 7 and 8) and are available for CSV export to enable further review and documentation by legal practitioners. Figure 7 demonstrates that the Dashboard shows: total clauses analyzed, non-compliant clauses, compliant clauses. In addition, the summary report consists of three main sections: (1) general contract overview (2) contractual strengths (3) improvement points with recommendations. The contract review pipeline produces a structured output comprising two components:

1. Compliance Summary: a comprehensive Arabic-language report generated by GPT-4o, covering (demonstrated in Figure 7).
   - Total number of reviewed clauses.
   - Number of compliant and non-compliant clauses.
   - Overview of contract strengths.
   - Identified violations with actionable recommendations.
2. Per-Clause Details: for each analyzed clause, the system records (demonstrated in Figure 8):
   - Clause text (original Arabic) - Compliance verdict:
     - Compliant: "النقطة القانونية صحيحة"
     - Non-compliant: "النقطة القانونية مخالفة للمادة {رقم} بسبب...". For each non-compliant clause, the original Saudi Labor Law article text is displayed alongside the verdict.
   - Referenced Saudi Labor Law articles.
   - Self-critique metadata (Approach D only)

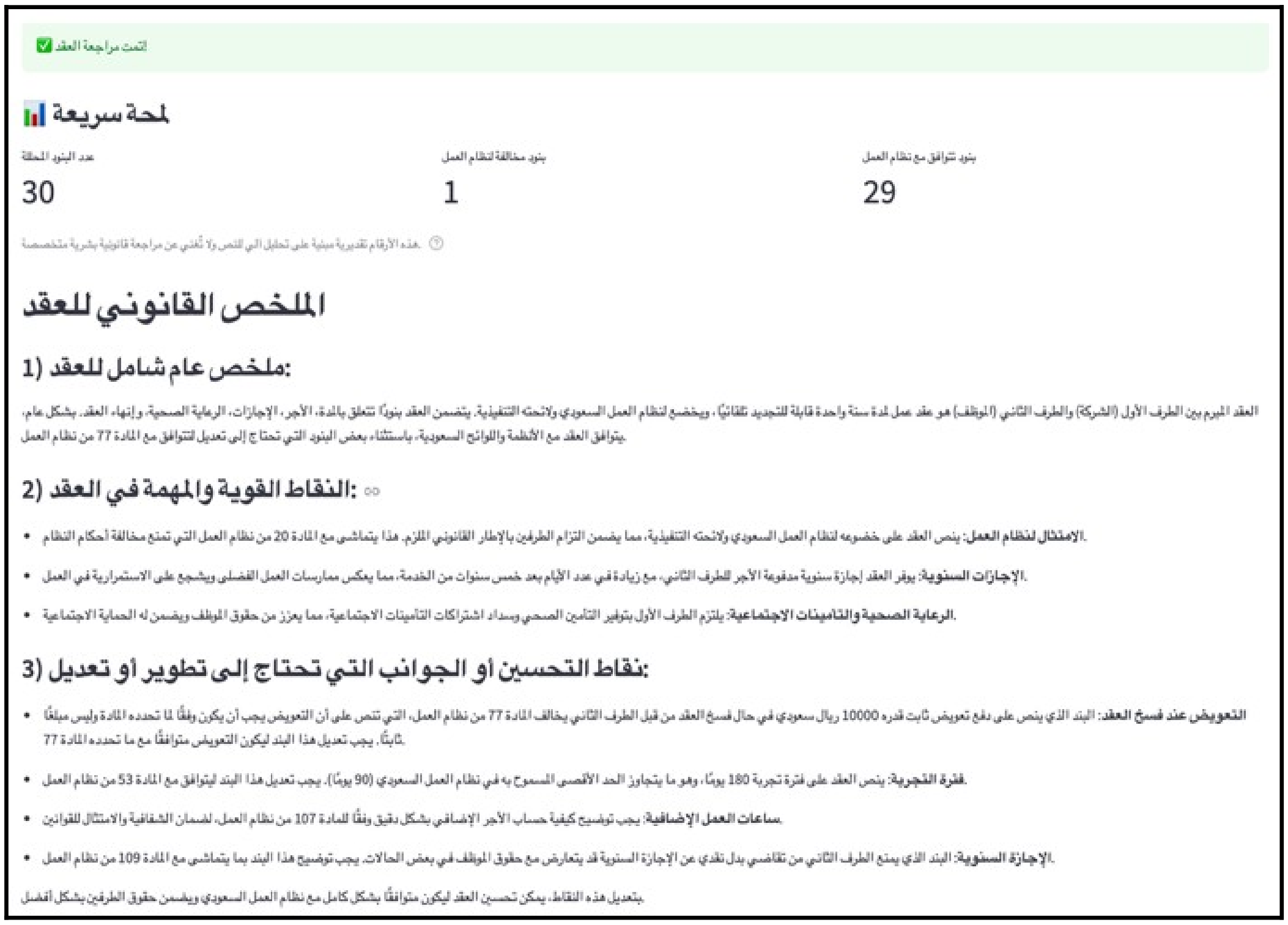

Figure 7: Summarization results from the proposed system

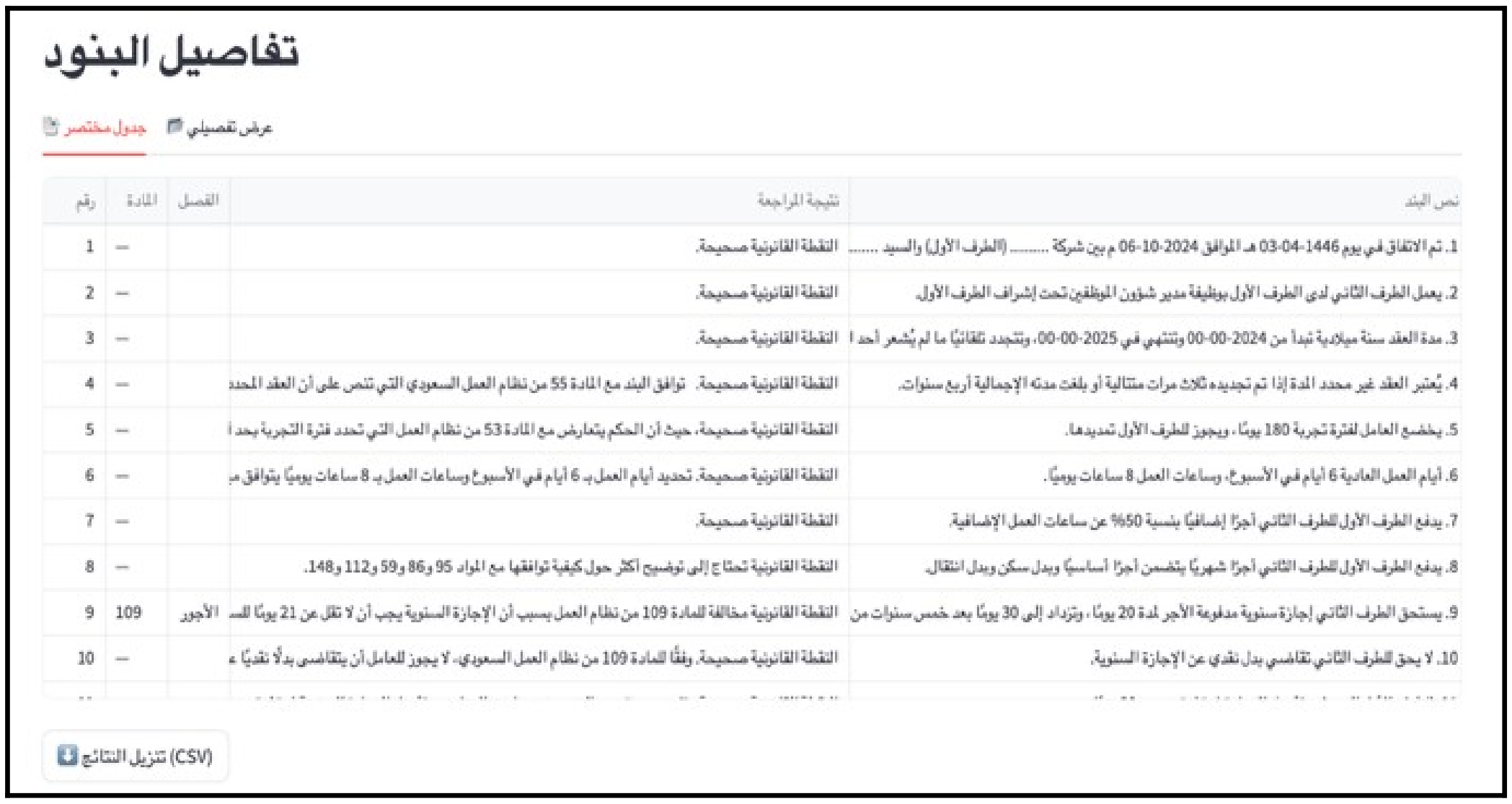

تفاصيل البنود

جدول مختصر

عرض تفصيلي

| رقم | المادة | الفصل | نتيجة المراجعة | نص البند |
| --- | --- | --- | --- | --- |
| 1 | — | | النقطة القانونية صحيحة. | 1. تم الاتفاق في يوم 1446-04-03 هـ الموافق 2024-10-06 م بين شركة ......... (الطرف الأول) والسيد ....... |
| 2 | — | | النقطة القانونية صحيحة. | 2. يعمل الطرف الثاني لدى الطرف الأول بوظيفة مدير شؤون الموظفين تحت إشراف الطرف الأول. |
| 3 | — | | النقطة القانونية صحيحة. | 3. مدة العقد سنة ميلادية تبدأ من 2024-00-00 وتنتهي في 2025-00-00، وتتجدد تلقائيًا ما لم يُشعر أحد ا |
| 4 | — | | النقطة القانونية صحيحة. توافق البند مع المادة 55 من نظام العمل السعودي التي تنص على أن العقد المحدد | 4. يُعتبر العقد غير محدد المدة إذا تم تجديده ثلاث مرات متتالية أو بلغت مدته الإجمالية أربع سنوات. |
| 5 | — | | النقطة القانونية صحيحة، حيث أن الحكم يتعارض مع المادة 53 من نظام العمل التي تحدد فترة التجربة بحد أ | 5. يخضع العامل لفترة تجربة 180 يومًا، ويجوز للطرف الأول تمديدها. |
| 6 | — | | النقطة القانونية صحيحة. تحديد أيام العمل بـ 6 أيام في الأسبوع وساعات العمل بـ 8 ساعات يوميًا يتوافق مـ | 6. أيام العمل العادية 6 أيام في الأسبوع، وساعات العمل 8 ساعات يوميًا. |
| 7 | — | | النقطة القانونية صحيحة. | 7. يدفع الطرف الأول للطرف الثاني أجرًا إضافيًا بنسبة 50% عن ساعات العمل الإضافية. |
| 8 | — | | النقطة القانونية تحتاج إلى توضيح أكثر حول كيفية توافقها مع المواد 95 و86 و59 و112 و148. | 8. يدفع الطرف الأول للطرف الثاني أجرًا شهريًا يتضمن أجرًا أساسيًا وبدل سكن وبدل انتقال. |
| 9 | 109 | الأجور | النقطة القانونية مخالفة للمادة 109 من نظام العمل بسبب أن الإجازة السنوية يجب أن لا تقل عن 21 يومًا للسـ | 9. يستحق الطرف الثاني إجازة سنوية مدفوعة الأجر لمدة 20 يومًا، وتزداد إلى 30 يومًا بعد خمس سنوات من |
| 10 | — | | النقطة القانونية صحيحة. وفقًا للمادة 109 من نظام العمل السعودي، لا يجوز للعامل أن يتقاضى بدلًا نقديًا عـ | 10. لا يحق للطرف الثاني تقاضي بدل نقدي عن الإجازة السنوية. |

تنزيل النتائج (CSV)

Figure 8: Contract clauses details result from the system

# 4. SYSTEM EVALUATION

To assess and optimize the system performance, a comprehensive evaluation framework was conducted using six-metric framework covering surface-level alignment, semantic closeness, and legal fidelity, with overall performance summarized using the mean evaluation metric scores. All model configurations were evaluated against the AraEmpCont gold-standard test set, with cost and processing time compared against human legal expert benchmarks established in prior studies (Martin et al., 2024; Whitehouse et al., 2025).

We structured systematic comparisons between human legal experts and multiple AI model configurations to benchmark how different approaches perform relative to traditional human review. Following previous studies of LLM-based contract and invoice review (Martin et al., 2024; Whitehouse et al., 2025), we adapted their benchmarking framework to the context of Arabic employment contract review under the Saudi Labor Law.

## 4.1 Model Refinement and Benchmarking Methodology

The model refinement process follows an iterative approach designed to continuously improve performance after initial training. The refinement cycle incorporates two key components:

- Accuracy assessment: where model outputs are regularly evaluated against expert-validated gold labels to identify performance gaps and systematic errors.
- Performance metrics: cost-efficiency, accuracy, and processing speed are tracked following benchmarks established in Better Call GPT (Martin et al., 2024) and Better Bill GPT (Whitehouse et al., 2025).

In contract review, Martin et al. (2024) found that the best LLM (GPT-4-1106) achieved an F-score of 0.87 for issue determination, comparable to legal process outsourcers and close to junior lawyers, while being up to 77 times faster than junior lawyers and reducing cost by more than 99.97% (Tables 2, 4 and 5). In a follow-up study on legal invoice review, Whitehouse et al. (2025)

reported F-scores of up to 0.92, review speeds 50–80 times faster than human reviewers, and cost reductions of over 99% (Tables 1, 3 and 4).

**Domain Adaptation for Arabic Legal Context.** Our evaluation compares AI model configurations against junior and senior labor-law practitioners whose review time and cost were obtained through a structured survey (Section 5.4). The comparison covers seven key dimensions:

- **Compliance accuracy:** the frequency with which the model’s output matches the reference classification established by experts, which is quantified using six evaluation metrics (Tables 2 and 3).
- **Style clarity:** the readability, structure and professional tone of the model's output relative to human legal writing.
- **Hallucination risk:** the probability that the model cites non-existing or irrelevant Saudi Labor Law articles or gives legally unsupported justifications.
- **Consistency:** the degree to which the same input yields the same verdict across runs and reviewers.
- **Scalability:** the ability to handle growing contract volumes and to remain current with amendments to the Saudi Labor Law.
- **Time per Contract:** the processing time needs to review one employment contract.
- **Cost per Contract:** the financial cost of reviewing one contract using API costs for AI systems and hourly rates for human reviewers.

Metrics were computed using the RAGAS evaluation framework, with GPT-4o-mini serving as the evaluator language model for LLM-based metrics and OpenAI’s text-embedding-ada-002 embeddings (Subsection 4.2) for semantic similarity calculation.

To systematically evaluate the proposed system, we conducted comprehensive experiments comparing four distinct model configuration families: LLM baseline models (general-purpose LLMs without fine-tuning or retrieval), fine-tuned LLMs (domain-specialized through training on the AraEmpCont dataset), RAG-enhanced models (combining LLMs with FAISS-based retrieval of relevant Saudi Labor Law provisions), and hybrid models (combining fine-tuned LLM with RAG). The detailed architecture and rationale for each configuration are presented in Subsection 3.3.2, with experimental results Subsection 5.3.

## 4.2 Evaluators

To ensure consistent and unbiased scoring across all experimental configurations, a single evaluator model was applied uniformly to all fine-tuned, RAG, Hybrid, and Baseline configurations, avoiding interpretation bias that could arise from using different evaluators for different model families.

GPT-4o-mini served as the sole evaluator model, deployed within the RAGAS evaluation framework (Es et al., 2024) with temperature set to 0 to ensure deterministic, reproducible scoring. RAGAS (Retrieval-Augmented Generation Assessment) is an LLM-as-judge evaluation framework that employs language models as judges to assess the quality of RAG system outputs. In this study, all metrics were computed against the gold-standard reference.

Retry mechanisms (`max_retries=4`) and timeout safeguards (350 seconds per evaluation call) were configured to ensure evaluation stability and prevent failures due to API rate limits or network variability. Parallel evaluation was configured with up to four concurrent workers (`max_workers=4`) to accelerate metric computation across the test set.

For semantic similarity calculation, OpenAI's text-embedding-ada-002 model, the default OpenAI embedding model, was used to encode both generated and gold-standard reference outputs into dense vector representations for cosine similarity computation within the RAGAS framework. This evaluation embedding model is separate from the retrieval embedding model: the FAISS index (Section 3.3.2) was built with text-embedding-3-large, whereas text-embedding-ada-002 was used only for computing the Semantic Similarity metric. Using a different model for scoring avoids rewarding outputs simply for sharing the retriever's embedding space.

All evaluation results are systematically stored as structured CSV files in two formats: per-sample results containing individual clause-level metric scores for each model configuration, and aggregated performance summaries containing mean scores across all test samples to facilitate cross-model comparison, reproduction, and downstream analysis.

## 4.3 Evaluation Metrics

The evaluation pipeline consistently applied six metrics across all experimental configurations, Baseline, Fine-Tuned, RAG, and Hybrid, ensuring full comparability across model families and experiment types. All six metrics were implemented using the RAGAS evaluation framework. The following describes each metric with its rationale and application to Arabic employment contract compliance review:

1. Exact Match:

   - Definition: A strict binary metric that checks if the model’s output matches the gold reference character by character.

   - Application to Arabic contracts review: Particularly useful when the expected answers are short categorical verdicts such as:

      a. "النقطة القانونية صحيحة"

      b. "النقطة القانونية مخالفة للمادة 93"

   - Limitation: Overly rigid. It penalizes outputs that are semantically correct but worded differently (e.g., "النقطة صحيحة" vs. "النقطة القانونية صحيحة"), both conveying the same meaning but scoring as incorrect.

   - Interpretation:

      a. Higher values → strong alignment with the gold labels, especially for fine-tuned models trained on these exact phrases.

      b. Lower values → does not necessarily indicate an incorrect output; the model may be using different but legally valid wording.

2. BLEU Score:
   - Definition: Measures n-gram overlap between the model output and the gold-standard reference.
   - Purpose: Captures partial correctness by rewarding outputs that share overlapping word sequences even if the entire output is not identical.
   - Application to Arabic contracts review: Useful for the Saudi Labor Law compliance review where legal phrases are often rigid and precise wording carries legal significance.
   - Limitation: Fails to capture meaning when synonyms or paraphrasing are used; two sentences with identical meaning but different words get low scores.
   - Interpretation:
     a. Higher values → model outputs closely mirror the surface form of legal phrasing in the gold standard.
     b. Lower values → model either paraphrased excessively or diverged from canonical legal language.
3. Semantic Similarity:
   - Definition: A metric that measures whether two sentences express the same meaning regardless of wording differences. It is computed using OpenAI's text-embedding-ada-002 model to measure the cosine similarity between vector representations of generated and reference outputs.
   - Purpose: Checks whether outputs are semantically aligned with gold-standard references even when phrased differently.
   - Application to Arabic contracts review: Essential for Arabic contracts, where equivalent legal judgments can be expressed using different vocabulary or syntactic structures.
   - Example: "صحيح" vs. "متوافق مع النظام" → different wording, same meaning.
   - Limitation: Performance depends on the quality of the embedding model; embeddings trained on general text may underperform on domain-specific Arabic legal terminology.
   - Interpretation:
     a. Higher values → strong semantic alignment, ideal for fine-tuned models and RAG-generated explanations.
     b. Lower values → model diverged semantically, producing misleading or contextually irrelevant content.

4. Factual Correctness:
   - Definition: An LLM-based evaluation where the evaluator (GPT-4o-mini) assesses whether legal claims in the output are factually valid.
   - Purpose: Ensures that references to Saudi Labor Law articles are not hallucinated and correspond to actual statutory provisions.
   - Application to Arabic contracts review: Especially important in RAG and hybrid setups, where retrieval is expected to ground verdicts in authoritative legal text.
   - Limitations:
      a. Relies on the evaluator LLM's legal knowledge, which may be imperfect.
      b. May miss subtle legal errors requiring deep domain expertise.
   - Interpretation:
      a. Higher values → the model not only predicts the correct compliance verdict but also supports it with accurate legal reasoning and correct article references.
      b. Lower values → indicates hallucinations, fabricated article citations, or misinterpretation of retrieved content.
5. Answer Accuracy:
   - Definition: An LLM-judged metric (RAGAS AnswerAccuracy, with GPT-4o-mini as judge) that measures agreement between the model's output and the gold-standard reference. Two independent judge prompts each rate the output 0 (no match), 2 (partial match) or 4 (full match), and the two normalized ratings are averaged, giving a per-clause score of 0, 0.25, 0.5, 0.75 or 1.
   - Purpose: Core classification metric, the primary task is determining whether a clause is legally acceptable or violates the Saudi Labor Law.
   - Example:
      a. Gold: "مخالفة للمادة 77"
      b. Model: "النقطة القانونية صحيحة" → scored 0 (verdict contradicts the reference).
   - Limitations:
      a. Doesn't capture explanation quality.

b. Assigns partial credit, so a score below 1 may reflect a correct verdict with an incomplete justification; it is therefore not a pure classification accuracy, and depends on the judgement of the evaluator LLM.

   - Interpretation:

      a. Higher values → reliable compliance classification, the model consistently agrees with human-labeled ground truth.

      b. Lower values → high-risk in deployment contexts, as frequent misclassification of non-compliant clauses as compliant could result in undetected labor law violations.

6. Answer Relevancy:

   - Definition: Measures whether the model output is focused, concise and relevant to the input contract clause.

   - Purpose: Detects verbose, generic, or off-topic outputs that do not directly address the clause under review.

   - Application to Arabic contracts review: Critical for RAG configurations, ensuring the model does not drift into unrelated retrieved articles or generate content outside the contract context.

   - Limitations: May penalize thorough but verbose explanations that are technically correct, as length is treated as a potential indicator of irrelevance.

   - Interpretation:

      a. Higher values → concise, on-topic answers grounded in the contract clause and retrieved Saudi Labor Law provisions.

      b. Lower values→ indicates “noise” in model outputs such as generic legal filler, irrelevant details, or misuse of retrieved context.

Using all six metrics together provides a comprehensive view of model performance across complementary dimensions. A model may achieve high semantic similarity but low factual correctness; producing outputs that are linguistically plausible but cite incorrect or hallucinated legal articles. Conversely, a model may achieve high answer accuracy but low answer relevancy, indicating a correct compliance verdict accompanied by an unfocused or off-topic explanation. This multi-metric framework ensures that no single dimension of performance is evaluated in isolation, providing a complete and balanced assessment of each model configuration’s strengths and limitations.

# 5. RESULTS ANALYSIS AND DISCUSSION

This section presents the results of experiments conducted to evaluate the performance of the proposed system for automated Arabic employment contract compliance review under the Saudi Labor Law. We evaluated eighteen model configurations across six metrics to assess the individual and combined effects of fine-tuning and RAG on compliance detection performance. The configurations comprised nine models: seven baseline models (GPT-3.5-turbo, GPT-4.1-mini, GPT-4.1, GPT-4o, GPT-5-mini, GPT-5-nano, and o4-mini) and two fine-tuned variants (ft-GPT-4.1-mini and ft-GPT-4.1). Each model was evaluated both with and without RAG augmentation, yielding eighteen total configurations.

**Evaluation Methodology.** All configurations were evaluated on a reserved test set comprising 227 employment contract clauses drawn from the Saudi Labor Law. Each clause was individually reviewed against its corresponding Saudi Labor Law articles, with ground truth labels established through a multi-stage human-in-the-loop annotation pipeline: GPT-4.1 generated initial candidate labels, a domain expert practitioner reviewed all 250 candidate clauses, and a senior practitioner lawyer conducted a comprehensive re-review, achieving 93.6% raw agreement on review disposition. The senior expert's final decisions constitute the definitive ground truth labels used for evaluation.

**Evaluation Metric.** Model performance was assessed using six complementary metrics covering three evaluation dimensions. The first dimension captures surface-level text alignment through Exact Match, which checks whether the generated output is identical character by character, to the reference output (Subsection 4.3), and BLEU Score, which quantifies n-gram overlap between the two. The second dimension captures semantic closeness through Semantic Similarity, computed using OpenAI embeddings (text-embedding-ada-002) to measure the cosine similarity between vector representations of generated and reference outputs. The third dimension captures legal and factual fidelity through three LLM-based metrics, Factual Correctness, Answer Accuracy, and Answer Relevancy, all evaluated using GPT-4o-mini as a single unified evaluator to ensure fair and consistent comparisons across all configurations. Together, these six metrics ensure that models are not rewarded for reproducing surface phrasing at the expense of legal accuracy.

To contextualize AI performance against real-world legal practice, each model configuration was compared with human legal practitioners along the seven dimensions defined in Section 4.1: compliance accuracy, style clarity, hallucination risk, time per contract, cost per contract, consistency and scalability. Compliance accuracy is reported quantitatively in Tables 2 and 3. The remaining dimensions are summarized in Table 4, and style is discussed further in Table 5.

## 5.1 Experimental Setup

The system was implemented in Python using the OpenAI API for model inference and the LangGraph framework for pipeline orchestration. The contract review pipeline is structured as a directed state graph comprising five sequential processing nodes: contract loading, clause segmentation, compliance analysis, loop control, and summary generation.

The system accepts employment contracts in PDF, DOCX, and plain text formats, using pdfplumber for PDF text extraction, python-docx for DOCX processing, and UTF-8 encoding for Arabic plain text files. Contract segmentation is performed by GPT-4o at the legal clause level rather than fixed token boundaries, ensuring each segment corresponds to a complete and coherent legal provision. All model inference calls were configured with temperature=0, except o4-mini and the GPT-5 models, which do not accept a temperature parameter and were run at default settings (GPT-5 with minimal reasoning effort).

## 5.2 Experimental Approaches and Model Selection

The four approaches described in Section 3.3.2 were evaluated as follows. Approach A tested seven general-purpose models (GPT-3.5-turbo, GPT-4.1-mini, GPT-4.1, GPT-4o, GPT-5-mini, GPT-5-nano, and o4-mini) under zero-shot prompting, spanning three model generations and several capacity tiers. Approach B fine-tuned GPT-4.1-mini and GPT-4.1, which were selected because they were fine-tunable at the time of experimentation, cover the size range of the GPT-4.1 family, and allow direct comparison with their baseline counterparts. Approach C combined the same seven models with the RAG system. Approach D combined the two fine-tuned models with RAG and self-critique validation, enabling a four-way comparison for each base model (baseline, fine-tuned, RAG, and Hybrid). Hybrid configurations were not built for the other five models because they were not fine-tuned. Because the Hybrid also adds self-critique and MMR retrieval, its gains over Approach C are not attributable to fine-tuning alone.

## 5.3 Overall Performance Analysis

We adopt the following naming convention throughout this analysis: the "ft-" prefix indicates fine-tuned models (e.g., ft-GPT-4.1), Table 2 presents mean evaluation metric scores for configurations with RAG augmentation, and Table 3 presents mean evaluation metric scores for configurations without RAG augmentation. Thus, "ft-GPT-4.1" in Table 2 refers to the fine-tuned GPT-4.1 model with RAG, while "ft-GPT-4.1" in Table 3 refers to the same model without RAG. Tables 2 and 3 present the mean evaluation metric scores for all eighteen model configurations with and without RAG augmentation respectively, computed across the 227 AraEmpCont gold-standard test clauses.

Results demonstrate that using fine-tuned models with RAG augmentation achieved the highest semantic similarity, factual correctness and answer accuracy of all configurations as shown in Table 2. The ft-GPT-4.1 reached 98.4% semantic similarity and 78.7% factual correctness, while ft-GPT-4.1-mini reached the highest answer accuracy (72.58%). In contrast, Table 3 demonstrates the performance of the models without using RAG. The ft-GPT-4.1 model outperformed its base model on semantic similarity, factual correctness and answer accuracy. On the other hand, ft-GPT-4.1-mini model scored below its base model on these metrics. This indicates that fine-tuning on the AraEmpCont dataset is most effective when combined with retrieved statutory text, and that the smaller model in particular depends on retrieval to apply the patterns learned during fine-tuning. The synergistic combination of learned domain expertise and explicit legal grounding enables the Hybrid model to produce more accurate, factually correct, and legally defensible compliance assessments than either approach alone.

Table 2: Mean evaluation metric scores for model configurations with RAG augmentation

| **Metrics** | **EM** | **BLEU** | **SS** | **FC** | **AA** | **AR** |
|---|---|---|---|---|---|---|
| **Models** | | | | | | |
| **ft-GPT-4.1-mini** | 0.4978 | 0.1321 | 0.9819 | 0.7778 | 0.7258 | 0.8157 |
| **ft-GPT-4.1** | 0.4978 | 0.1386 | **0.9840** | 0.7870 | 0.7104 | 0.8135 |
| **GPT-4.1-mini** | 0.4802 | 0.1372 | 0.9822 | 0.7560 | 0.7070 | 0.8151 |
| **GPT-4.1** | 0.2423 | 0.2323 | 0.9732 | 0.7487 | 0.6663 | 0.8139 |
| **GPT-3.5-turbo** | 0.0222 | 0.3026 | 0.9528 | 0.5854 | 0.6044 | 0.8169 |
| **GPT-4o** | 0.0881 | 0.3382 | 0.9732 | 0.7213 | 0.6432 | 0.8128 |
| **GPT-5-mini** | 0.4846 | 0.0665 | 0.9725 | 0.7155 | 0.6762 | 0.8067 |
| **GPT-5-nano** | 0.4581 | 0.0562 | 0.9669 | 0.6559 | 0.5969 | 0.7977 |
| **o4-mini** | 0.4934 | 0.0105 | 0.9603 | 0.6373 | 0.5539 | 0.8081 |

EM=Exact Match, SS=Semantic Similarity, FC=Factual Correctness, AA=Answer Accuracy, AR=Answer Relevancy

Table 3: Mean evaluation metric scores for model configurations without RAG augmentation

| **Metrics** | **EM** | **BLEU** | **SS** | **FC** | **AA** | **AR** |
|---|---|---|---|---|---|---|
| **Models** | | | | | | |
| **ft-GPT-4.1-mini** | 0.2819 | 0.1039 | 0.9479 | 0.4462 | 0.3911 | 0.8272 |
| **ft-GPT-4.1** | 0.4889 | 0.1162 | **0.9771** | 0.6994 | 0.6256 | 0.8154 |
| **GPT-4.1-mini** | 0.4229 | 0.3300 | 0.9501 | 0.5491 | 0.5154 | 0.8179 |
| **GPT-4.1** | 0.4889 | 0.3724 | 0.9609 | 0.6729 | 0.6090 | 0.8173 |
| **GPT-3.5-turbo** | 0 | 0.1909 | 0.9219 | 0.3719 | 0.4681 | 0.8387 |
| **GPT-4o** | 0.4537 | 0.3461 | 0.9563 | 0.6159 | 0.5539 | 0.8138 |
| **GPT-5-mini** | 0.4097 | 0.0866 | 0.9599 | 0.6419 | 0.5859 | 0.8109 |
| **GPT-5-nano** | 0.2920 | 0.0520 | 0.9319 | 0.5161 | 0.4325 | 0.5780 |
| **o4-mini** | 0.2522 | 0.1311 | 0.9469 | 0.4948 | 0.4889 | 0.8158 |

EM=Exact Match, SS=Semantic Similarity, FC=Factual Correctness, AA=Answer Accuracy, AR=Answer Relevancy

The analysis of Tables 2 and 3 demonstrates that RAG improves semantic similarity, factual correctness and answer accuracy for all nine models, although exact match, BLEU and answer relevancy decreased for several models. GPT-4.1 achieved 66.63% answer accuracy with RAG (Table 2) compared to 60.90% without RAG (Table 3), representing a 5.73 percentage point improvement (9.4% relative gain). GPT-3.5-turbo showed a more pronounced improvement, rising from 46.81% to 60.44% answer accuracy (+13.63 percentage points, +29.1% relative gain), confirming that explicit legal grounding particularly benefits models with weaker parametric knowledge. These results confirm that retrieval augmentation provides substantial value even for models not domain-specialized through fine-tuning.

The fine-tuned models demonstrated strong performance even without RAG augmentation. ft-GPT-4.1 achieved 62.56% answer accuracy without RAG (Table 3), outperforming most baseline models. However, performance increased to 71.04% when combined with RAG (Table 2), demonstrating that domain specialization and explicit retrieval grounding provide complementary benefits. Fine-tuning teaches the model to recognize legal patterns and compliance structures, while RAG provides the specific statutory text needed to ground those patterns in authoritative legal sources, yielding superior performance when both approaches are combined.

**Effect of Fine-Tuning.** With RAG, the fine-tuned models outperformed all baseline models on factual correctness and answer accuracy. With RAG augmentation, ft-GPT-4.1 achieved 78.7% factual correctness compared to 75.60% for the best baseline model (GPT-4.1-mini), a 3.10 percentage point advantage (4.1% relative). Without RAG, the gap narrowed to 2.65 percentage points: ft-GPT-4.1 reached 69.94% factual correctness while baseline GPT-4.1 achieved 67.29% and GPT-4.1-mini achieved 54.91%. For answer accuracy, ft-GPT-4.1 with RAG achieved 71.04% compared to 66.63% for baseline GPT-4.1 with RAG, representing a 4.41 percentage point improvement (6.6% relative gain).

Fine-tuned models maintained semantic similarity above 0.947 across all experimental conditions, while baseline models ranged from 0.922 to 0.982, confirming that fine-tuning did not reduce semantic coherence. Fine-tuned models demonstrated three key strengths: first, domain-specific training reduced hallucinations and strengthened factual correctness; second, ft-GPT-4.1 exhibited strong semantic reliability, maintaining alignment with intended compliance judgments across varied response wording; third, these models showed enhanced robustness in detecting direct legal violations, such as incorrect termination compensation calculations under Article 77 (المادة ٧٧), consistently identifying both the violation and the governing statutory provision.

**RAG's Differential Impact.** RAG substantially improved performance across all model configurations, with smaller models and those lacking domain expertise demonstrating the greatest gains. The most dramatic improvement occurred with ft-GPT-4.1-mini, which increased from 44.62% to 77.78% factual correctness (+74.3% relative improvement) and from 39.11% to 72.58% answer accuracy (+85.6% relative improvement) when combined with RAG. This substantial gain enabled the smaller model to match ft-GPT-4.1: 0.92 points lower on factual correctness and 1.54 points higher on answer accuracy.

Baseline models demonstrated consistent but more modest improvements with RAG augmentation: GPT-4.1-mini showed +37.7% relative improvement in factual correctness (54.91% to 75.60%), GPT-3.5-turbo showed +57.4% (37.19% to 58.54%), and o4-mini showed +28.7% (49.48% to 63.73%). RAG augmentation proved especially effective for nuanced legal violations, including termination compensation calculations, wage deduction caps, and staged sick-leave provisions, where models consistently cited correct statutory articles and tied compliance verdicts to specific operative conditions. This capability manifested in higher factual correctness scores and stable answer relevancy (ranging approximately 80–82%) across all RAG configurations.

Synergistic Mechanisms (Hybrid Approach). The combination of fine-tuning and RAG addresses complementary aspects of legal reasoning, producing performance gains in factual correctness and answer accuracy that surpassed both the fine-tuned-only and RAG-only configurations of the same base model. Fine-tuning provides domain expertise including: legal reasoning patterns aligned with how legal experts assess contract compliance; compliance decision boundaries corresponding to specific regulatory thresholds (e.g., "يخضع الطرف الثاني لفترة تجربة بحد أقصى ١٨٠ يوماً"); and response structures specific to Saudi Labor Law that mirror professional legal assessment format. RAG provides authoritative legal evidence through retrieved statutory text and enables explicit article citations that ground compliance verdicts in specific legal provisions.

This synergy is most clearly demonstrated by the performance trajectory of ft-GPT-4.1-mini across configurations. Fine-tuning alone (Table 3) achieved only 44.62% factual correctness and 39.11% answer accuracy — insufficient for production deployment. Adding RAG to baseline GPT-4.1-mini (Table 2) raised factual correctness to 75.60% and answer accuracy to 70.70%, demonstrating RAG's substantial standalone contribution. Combining ft-GPT-4.1-mini with RAG yielded 77.78% factual correctness and 72.58% answer accuracy, representing absolute gains of +33.16 and +33.47 percentage points over fine-tuning alone, and within 0.92 percentage points of the larger ft-GPT-4.1 (78.7%) on factual correctness despite being the smaller model.

The larger model's improvement from RAG was less dramatic in relative terms: ft-GPT-4.1 improved from 69.94% to 78.7% factual correctness with RAG (+12.5% relative improvement), compared to ft-GPT-4.1-mini's +74.3% relative gain. This reflects that ft-GPT-4.1's stronger baseline already incorporates robust domain expertise from fine-tuning, so RAG primarily provides evidential grounding and citation support rather than compensating for fundamental knowledge gaps. For the smaller model, RAG both compensates for limited parametric capacity and provides explicit legal grounding, yielding substantially larger relative gains. Across both Hybrid configurations, semantic similarity reached 0.9819–0.9840, comparable to the best RAG-only configuration (GPT-4.1-mini, 0.9822), indicating that Hybrid’s gains in factual correctness and answer accuracy were achieved without any loss of semantic alignment with the reference answers. These results establish the Hybrid configuration as the state-of-practice approach for Arabic labor law clause compliance checking, with the FAISS retrieval index and fine-tuning serving as complementary rather than redundant components.

**Metric Interpretation.** Traditional NLP metrics reveal counterintuitive patterns when applied to legal compliance tasks. Fine-tuned models with RAG exhibited lower BLEU scores (0.132–0.139) despite superior semantic similarity and factual correctness, while baseline models showed higher BLEU scores (GPT-4.1: 0.232, GPT-4o: 0.338). This inverse relationship reflects fine-tuned models' appropriate prioritization of semantic correctness and explicit legal citations over surface-level text matching. This finding confirms that BLEU score is an inappropriate metric for evaluating Arabic legal compliance systems and should not be used as a primary performance indicator in this domain.

Answer relevancy showed minimal variation across most configurations (range: 0.798–0.839, SD: 0.009), with one notable exception: GPT-5-nano without RAG (57.80%), likely reflecting limited capacity for maintaining task focus without retrieval augmentation. Excluding this outlier, the consistency of answer relevancy indicates that neither fine-tuning nor RAG significantly affects task focus or output conciseness for adequately capable models. In contrast, factual correctness (SD: 0.119) and answer accuracy (SD: 0.093) varied substantially across the same 17 configurations, approximately 14× and 11× the variation in answer relevancy, confirming these as the most discriminative indicators of system capability for Arabic legal compliance detection. Standard deviations are sample standard deviations computed over the 17 configurations, excluding GPT-5-nano without RAG.

Deployment Implications. The results indicate that fine-tuning is most valuable when combined with retrieval. Using fine-tuning without RAG improved GPT-4.1 only slightly and reduced the performance of GPT-4.1-mini, whereas with RAG both fine-tuned models outperformed their base models. ft-GPT-4.1-mini with RAG (77.78% factual correctness, 72.58% answer accuracy) performed nearly equivalently to the larger ft-GPT-4.1 (within 1–2 percentage points), demonstrating that smaller, more cost-effective models can achieve production-grade performance when equipped with both domain expertise and retrieval augmentation.

However, the 71–73% answer accuracy achieved by the best-performing configurations indicates that fully autonomous deployment remains premature. The 27–29% error rate necessitates a human-in-the-loop deployment model in which the system serves as a decision support tool rather than an autonomous adjudicator. In practical implementation, the system should flag potentially non-compliant clauses with specific article citations, enabling legal professionals to efficiently validate flagged provisions by consulting the authoritative sources directly. This hybrid human-AI workflow leverages the speed and coverage of the automated system while maintaining the legal expertise and judgment necessary for high-stakes compliance decisions.

## 5.4 Comparative Performance of AI Models and Human Legal Experts

A structured comparison across compliance accuracy, hallucination risk, time per contract, cost per contract, consistency and scalability (Table 4) reveals a clear performance hierarchy among the evaluated configurations relative to human legal expertise.

Human lawyers remain the gold standard for legal alignment, estimated by the surveyed practitioners at ≥95%, with strong contextual judgment, nuanced reasoning, and low hallucination risk. Based on a structured survey conducted with three senior labor law practitioners, a junior lawyer specializing in labor law requires 1–3 hours to review an employment contract at a cost of 300–500 Saudi Riyals (~$80–$133) per hour, while a senior lawyer requires 30 minutes to 2 hours at a cost of 1,000–2,000 Saudi Riyals (~$266–$533) per hour.

As shown in Table 4, expert lawyers set the stylistic benchmark with balanced and persuasive outputs. GPT-4.1 and GPT-4o were closest to human legal writing, while GPT-3.5-turbo and GPT-4.1-mini produced minimal and robotic responses lacking legal nuance. Fine-tuned models were concise and domain-precise, whereas RAG configurations tended toward verbosity. Regarding hallucination risk, expert lawyers demonstrated very low risk due to professional judgment, while RAG and Hybrid configurations also achieved very low hallucination risk through explicit article citations grounding each verdict in authoritative statutory text.

Table 4: Performance comparison between AI model configurations and human expert

| Factor | Expert Lawyer | GPT-3.5 Turbo | GPT-4.1-mini | GPT-4.1 | GPT-4o | GPT-5-mini | Fine-tuned Models | RAG / Hybrid |
|---|---|---|---|---|---|---|---|---|
| **Style Clarity** | Balanced, persuasive | Minimal, blunt | Robotic, formulaic | Balanced, professional | Natural, polished | Verbose, over-explains | Minimal but precise | Verbose, academic |
| **Hallucination Risk** | Very low | High | Medium-High | Medium-Low | Low | Medium | Low | Very low (citations) |
| **Avg. Time per Contract** | 0.5 – 2 hours | ~20 sec | ~20 sec | ~27 sec | ~27 sec | ~35 sec | ~27–35 sec | ~40–45 sec |
| **Cost per Contract** | ~$133–$1,066 | $0.008–0.01 | $0.009–0.012 | $0.10–0.15 | $0.09–0.17 | $0.08–0.09 | $0.12–0.17 (training amortized) | $0.12–0.22 (retrieval cost) |
| **Consistency** | High but human-dependent | Low | Low-Medium | Medium | Medium-High | Medium | High | Very High |
| **Scalability** | Low (manual effort) | Very high | Very high | High | High | High | Medium (needs updating) | Medium-High |
| **Strengths** | Judgment, nuance, liability | Speed, cheap | Cheap, small footprint | Reliable, concise | Smooth balance of style & accuracy | Thorough, context-rich | Domain-specialist accuracy | Most fact-grounded |
| **Weaknesses** | Expensive, time-limited | Shallow, error-prone | Robotic, less nuanced | Still misses subtleties | Costlier than mini | Overlong, messy | Not flexible outside domain | Verbose, slower |

For processing time, the expert lawyer spends 0.5–2 hours per contract at $266–$533 per hour (approximately $133–$1,066 per contract), whereas baseline models completed reviews in 20–35 seconds at a cost below $0.20. RAG and Hybrid configurations required 40–45 seconds due to retrieval overhead, but remained at least 40× faster than the fastest human reviewer (45 s vs. 30 min).

In terms of consistency, expert lawyers demonstrated high but human-dependent performance, as review quality can vary depending on who is reviewing the contract and workload at the time. Baseline models showed low-to-medium consistency due to high error rates, while fine-tuned and RAG/Hybrid configurations achieved the highest consistency among all evaluated systems due to deterministic, temperature-zero inference.

In terms of scalability, automated models can process far more contracts simultaneously than a human reviewer. Baseline models support the highest throughput with no additional setup, while fine-tuned and RAG configurations maintain high throughput via API deployment but require periodic model updates and FAISS index maintenance respectively to remain current with regulatory changes.

Expert lawyers offer irreplaceable judgment and legal accountability but are expensive and time-limited. Baseline models are fast and cheap but shallow and error-prone, while GPT-4.1 and GPT-4o offer a reliable balance of accuracy and cost. Fine-tuned models achieve domain-specialist precision but lack flexibility outside the training domain, while RAG and Hybrid configurations are the most fact-grounded. The Hybrid configuration, combining fine-tuned legal reasoning with RAG retrieval and self-critique validation, represents the optimal balance of these properties, delivering domain specialization, fact-grounded retrieval, and quality assurance in a single cohesive pipeline at $0.12–$0.22 per contract and 40–45 seconds per review.

## 5.5 Output Style and Verbosity

Beyond quantitative performance metrics, the evaluated models exhibited distinct stylistic profiles with practical implications for legal document usability. Table 5 summarizes the style and verbosity characteristics of each configuration.

Table 5: Output style and verbosity profiles across model configurations

| Models | Style Profile | Verbosity Level |
|---|---|---|
| Human Expert | Persuasive, contextualized, practical | Balanced |
| GPT-3.5 | Minimal, blunt (“صحيحة/مخالفة”) | Minimal |
| GPT-4.1-mini | Robotic, formal, lacks nuance | Minimal-Medium |
| GPT-4.1 | Structured, professional, closer to legal reasoning | Balanced |
| GPT-4o | Polished, smoother language, still concise | Balanced |
| GPT-5-mini | Verbose, repetitive, sometimes circular | Verbose |
| Fine-tuned | Domain-specific, technical precision | Minimal (to the point) |
| RAG | Cautious, academic, citation-heavy | Verbose |

Expert lawyers produced balanced, persuasive, and contextually grounded outputs reflecting their expertise in Saudi labor law and regulatory practice. GPT-3.5-turbo generated minimal, blunt responses often reduced to single-word verdicts such as "صحيحة" or "مخالفة", while GPT-4.1-mini produced robotic and formulaic outputs lacking legal nuance, both occupying the minimal end of the verbosity spectrum.

GPT-4.1 and GPT-4o occupied the balanced middle ground, generating structured, professional, and polished outputs closest in style to human legal writing, making them the most readable among the baseline configurations. GPT-5-mini produced verbose and at times repetitive responses that, though thorough, slowed comprehension without proportional accuracy gains. Fine-tuned models generated minimal but domain-precise outputs, prioritizing technical accuracy and legal specificity over stylistic elaboration, appropriate for automated compliance classification. RAG and Hybrid configurations produced cautious, citation-heavy, and academically toned responses that were more verbose but maximally fact-grounded, with each verdict explicitly linked to a specific Saudi Labor Law article.

In summary, the style spectrum ranges from the minimal precision of GPT-3.5-turbo and fine-tuned models, through the balanced readability of GPT-4.1 and GPT-4o, to the verbose thoroughness of GPT-5-mini and RAG configurations. Human expert output represents the practical benchmark that combines conciseness, persuasiveness, and legal authority. Among the automated approaches, the Hybrid configuration comes closest in legal authority, being the most fact-grounded owing to its explicit article citations, although its outputs remain more verbose than those of human experts.

## 5.6 Summary

Overall, the choice of configuration depends on deployment priorities. Where speed and cost dominate, GPT-3.5-turbo and GPT-4.1-mini are the cheapest options, but their answer accuracy of 46–52% carries substantial compliance risk. GPT-4.1 and GPT-4o offer a practical balance (55–67% answer accuracy) with a professional output style. Where statutory accuracy is critical, the Hybrid configurations are the most appropriate choice (up to 72.58% answer accuracy), at the cost of additional retrieval latency and index maintenance. In all cases, the system should support, not replace, human legal review.

# 6. CONCLUSION AND FUTURE WORK

Despite advances in legal AI for English-language legal systems and in Arabic NLP, no prior work had addressed the automated verification of Arabic employment contracts against the Saudi Labor Law. Existing contract datasets and models are limited to English (Hendrycks et al., 2021; Koreeda and Manning, 2021; Aggarwal et al., 2021; Tewari, 2024) or to Arabic comprehension tasks (Al-Qurishi et al., 2022). This research addressed this gap by introducing AraEmpCont and evaluating fine-tuning, RAG, and Hybrid approaches for clause-level compliance review.

This study developed a structured workflow that begins by processing contract clauses, combining domain specific fine-tuning with RAG based on FAISS index to ensure legal grounding, legislative traceability, and compliance accuracy. The system processes Arabic employment contracts using structured, five-stage workflow implemented through the LangGraph framework, detailed in Section 5.1, which including contract loading, clause segmentation, compliance analysis, processing loop control, and summary generation, while supporting inputs PDF, docx, or plain text format.

AraEmpCont comprises 627 clauses for fine-tuning and 227 expert-validated test clauses, each labeled as compliant or non-compliant with reference to the relevant Saudi Labor Law article. Eighteen configurations across four approaches (Baseline, Fine-tuned, RAG, and Hybrid) were evaluated with six RAGAS-based metrics, using GPT-4o-mini as a single evaluator.

The experimental results yielded four principal findings. The first indicates that the use of baseline GPT models without adaptation performed poorly on the Saudi Labor Law compliance tasks, with factual correctness ranging from 37–67% and answer accuracy ranging from 43–61%.

This confirmed that general-purpose LLMs are insufficient for jurisdiction-specific legal compliance in Arab world without domain adaptation.

Second, fine-tuning alone gave mixed results as ft-GPT-4.1 achieved 69.94% factual correctness compared to 67.29% for the baseline GPT-4.1, whereas ft-GPT-4.1-mini scored below its base model (44.62% vs. 54.91%), indicating that fine-tuning without explicit statutory grounding is insufficient.

Third, using the retrieval mechanism RAG demonstrated that retrieval substantially compensates for the absence of fine-tuning, with RAG+GPT-4.1-mini achieving 75.60% factual correctness and 70.70% answer accuracy. These experiments confirmed that access to authoritative statutory text at inference time is a critical driver of legal accuracy.

Fourth, and most significantly, Hybrid configurations combining fine-tuning and RAG consistently achieved the highest factual correctness and answer accuracy: ft-GPT-4.1 with RAG reached 78.7% factual correctness and 71.0% answer accuracy, while ft-GPT-4.1-mini with RAG achieved 77.78% factual correctness and 72.58% answer accuracy, 0.92 percentage points below the larger model in factual correctness but 1.54 points higher in answer accuracy, demonstrating that smaller, cost-effective models can match the performance of larger models when augmented with effective retrieval and domain specialization.

An important ancillary finding was the inverse relationship between BLEU scores and legal accuracy: Hybrid and fine-tuned models achieved modest BLEU scores (≈0.13–0.14) yet outperformed all other configurations on factual correctness and answer accuracy, confirming that surface-level lexical overlap is an unreliable evaluation signal for Arabic legal compliance tasks where correct but succinctly formulated verdicts differ lexically from reference text.

Compared to human legal experts, who achieve 95%+ accuracy but require 0.5–2 hours and $266–$533 per hour, the Hybrid configuration delivers 71–73% answer accuracy and 77–79% factual correctness (Table 2) in 40–45 seconds at $0.12–$0.22 per contract, reducing cost by over 99% and processing time by over 97%.

## 6.1 Limitations and Future Work

Even with the contributions of this research, several limitations constrain the scope of this research which can shape future research directions. The proposed system achieves a factual correctness of 77–79% and an answer accuracy of 71–73%, which implies that approximately one in four compliance-related decisions remains incorrect. This error rate prevents fully autonomous deployment and makes the system suitable as a decision-support tool within a HITL workflow, where the legal lawyers need to verify the legal clauses and articles cited by the AI before making any binding decision.

Furthermore, the proposed system only supports contracts written in Arabic, whereas many employment contracts in Saudi Arabia are bilingual (in both Arabic and English). Therefore, extending the scope of the system to include the analysis of bilingual contracts, in compliance of the Saudi Labor Law, is an essential practical requirement for effective real-world implementation.

Addressing these limitations will be essential to advancing Arabic legal AI technologies, transitioning them from preliminary research models to reliable, scalable, and deployable tool, thereby tangibly enhancing access to legal services for the millions of employees and employers subject to the Saudi Labor Law system.

In conclusion, this research demonstrates both the potential and the limitations of AI systems in reviewing Arabic employment contract under the Saudi Labor Law. The significant performance improvements achieved through fine-tuning and the implementations of RAG system highlight the technical feasibility and practical value of AI assistance. The proposed system serves as a valuable decision-support tool capable of substantially enhancing the productivity of legal professionals while preserving the essential human expertise required for critical legal decisions. As discussed previously, future research should focus on bridging the remaining performance gap by refining retrieval mechanisms, strengthening reasoning capabilities, supporting multilingual, and conducting systematic error analysis to address specific failure modes. Such efforts will contribute to the evolution of AI-powered legal compliance systems and transforming them from mere assistive tools into reliable and trustworthy solutions.

## DATA AVAILABILITY STATEMENT

The AraEmpCont dataset generated for this study is publicly available on Hugging Face at https://doi.org/10.57967/hf/12324 (Al-Harigy, 2026). The code used in this study is available from the corresponding author on reasonable request.

## ETHICS STATEMENT

Ethical approval was not required for this study because it did not involve human participants, patients, or personal data. The AraEmpCont clauses were generated from the publicly available Saudi Labor Law, and the legal experts who validated the test set and the practitioners who provided time and cost estimates did so voluntarily as research collaborators, without any personal data being collected.

## AUTHOR CONTRIBUTIONS

LA-H: Conceptualization, Methodology, Supervision, Writing – original draft, Writing – review and editing, Software, Data curation, Formal analysis, Validation. HAl-N: Writing – review and editing, Conceptualization, Formal Analysis. All authors contributed to the article and approved the submitted version.

## FUNDING

The author(s) declare that no financial support was received for the research and/or publication of this article.

## CONFLICT OF INTEREST

The authors declare that the research was conducted in the absence of any commercial or financial relationships that could be construed as a potential conflict of interest.

## GENERATIVE AI STATEMENT

The authors declare that generative AI was used in this research. GPT-4.1 (OpenAI) was used to generate the AraEmpCont clauses; the evaluated OpenAI models (GPT-3.5-turbo, GPT-4o, GPT-4.1, GPT-4.1-mini, o4-mini, GPT-5-mini, and GPT-5-nano) produced the outputs under evaluation; GPT-4o (OpenAI) segmented contracts into clauses and generated compliance summaries within the proposed system; and GPT-4o-mini (OpenAI) served as the evaluator for the LLM-based metrics, as described in Section 4.2. Claude (Anthropic) was used for proofreading and language editing. The authors reviewed all AI-assisted outputs and take full responsibility for the content of this article.